\pdfoutput=1
\documentclass{article}

\usepackage{arxiv}

\usepackage[T1]{fontenc}
\usepackage[utf8]{inputenc}
\usepackage{lmodern}
\usepackage{tgtermes}
\usepackage{tgheros}

\usepackage{xurl}
\usepackage{booktabs}
\usepackage{amsmath}
\usepackage{amsfonts}
\usepackage{amssymb}
\usepackage{graphicx}
\usepackage[square,numbers,sort&compress]{natbib}
\usepackage[table]{xcolor}
\usepackage{tabularx}
\usepackage{xltabular}
\usepackage{xspace}
\usepackage{fontawesome5}
\usepackage{caption}
\usepackage{hyperref}

\definecolor{ravengold}{HTML}{9A7016}
\definecolor{ravenink}{HTML}{252923}

\newcolumntype{Y}{>{\centering\arraybackslash}X}
\newcolumntype{Z}{>{\raggedleft\arraybackslash}X}

\renewenvironment{abstract}
{%
  \centerline{\large\bfseries Abstract}%
  \setlength{\leftmargini}{0pt}%
  \begin{quote}%
}
{%
  \end{quote}%
}

\newsavebox{\insightboxbin}

\protected\def\appprefix{}
\newcommand\rrapptoc{\protected\def\appprefix{\appendixname~}\def\numberline##1{##1\quad}}

\newcommand{\tablenotestyle}{\leftskip=0pt\rightskip=0pt\parfillskip=0pt plus 1fil\relax}

\title{Relay-Router: A Model Routing System for Real-World Agents}
\renewcommand{\shorttitle}{Relay-Router: A Model Routing System for Real-World Agents}
\newcommand{\rrroles}{$^{\dagger}$Project lead.\quad $^{*}$Corresponding author.}
\author{Pengfei Yao, Junhao Yu, Chuanrui Hu$^{\dagger}$, Yunyun Han, Yafeng Deng$^{*}$\\[3pt]
  {\normalfont\small\faGithub~\href{https://github.com/evermind-ai/raven}{GitHub}\quad\textbar\quad\raisebox{-0.18em}{\includegraphics[height=1.05em]{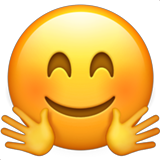}}~\href{https://huggingface.co/EverMind-AI}{Hugging Face}}}

\renewcommand{\headeright}{}
\renewcommand{\undertitle}{}

\fancypagestyle{evermindtitle}{%
  \fancyhf{}
  \fancyhead[L]{%
    \raisebox{-0.5\height}{\includegraphics[height=24pt]{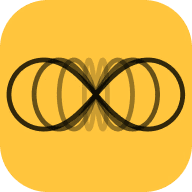}}%
    \hspace{6pt}%
    \raisebox{-0.5\height}{\includegraphics[height=14pt]{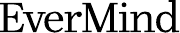}}%
  }
  
  \ifdefined\headruleskip\renewcommand{\headruleskip}{4pt}\fi
}

\hypersetup{
  colorlinks=true,
  linkcolor=ravengold,
  citecolor=ravengold,
  urlcolor=ravengold,
  pdftitle={Relay-Router: A Model Routing System for Real-World Agents},
  pdfauthor={Pengfei Yao, Junhao Yu, Chuanrui Hu, Yunyun Han, Yafeng Deng},
  bookmarksnumbered=true,
}


\begin{document}
\raggedbottom

\maketitle
{\renewcommand{\thefootnote}{}\footnotetext{\rrroles}}
\thispagestyle{evermindtitle}
\suppressfloats[t]

\begin{abstract}
Model routing aims to deliver frontier agent quality at lower inference cost, yet routers calibrated on list prices and static single-turn benchmarks falter in real-world workflows. In practice, task bottlenecks often surface only after environment interaction, making upfront dispatch unreliable; meanwhile, frequent mid-task switching triggers costly prefix-cache rewrites, and weaker models inflate both step counts and multi-turn rework. We present \textbf{Relay-Router}, which jointly models prefix-cache billing and usage inflation offline to select partner models by actual cost under quality constraints. At runtime, a fine-tuned 4B discriminative router leverages paired model cards and retrieved same-pair outcomes for two-stage relay routing: clear routine requests go directly to the weak model, while remaining tasks run on the strong model for the first three working steps before a single optional handoff. This bounds cache-rewrite overhead while adapting to recurring tasks without retraining. We also build a controlled user simulator grounded in large-scale real session statistics for fair, closed-loop multi-turn evaluation of task quality and actual cost. Across three model pairs in single-turn, multi-turn, and cross-harness multi-agent evaluations on TwinRouterBench$^*$, Relay-Router matches strong-model pass rates ($-0.5\%$ on average, $-2.1\%$ at worst) while \textbf{cutting mean actual cost by about 42\% (up to 62\%)}. At matched cost, it \textbf{outperforms random routing by 3.0\% on average}, surpassing eight mainstream baselines (vs.\ 2.4\% for the runner-up, R2-Router).
\end{abstract}

\begin{figure}[!htbp]
\centering
\includegraphics[width=0.90\linewidth]{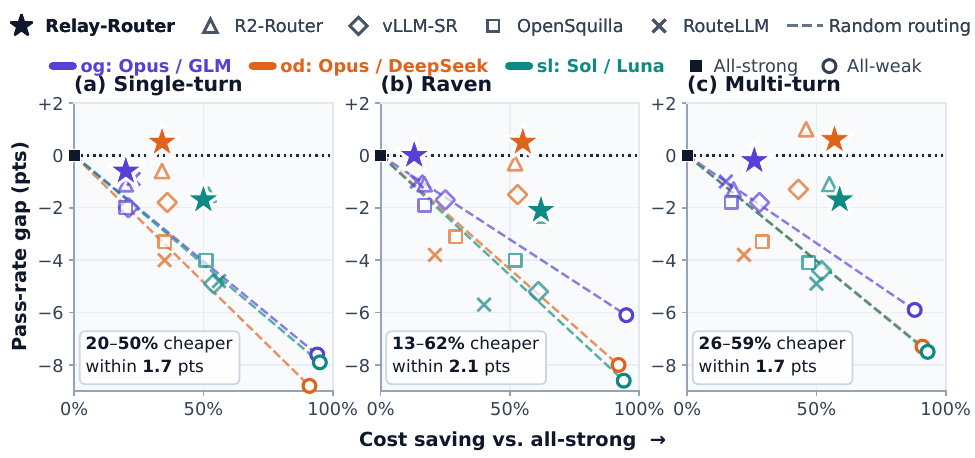}
\caption{Actual inference cost savings and overall pass-rate differences of Relay-Router relative to Strong Throughout across the nine settings. Dashed lines denote cost-matched random routing; vertical distance above each line indicates matched-cost net gain.}\label{fig:1}
\end{figure}

\clearpage
\pagestyle{empty}
\setcounter{tocdepth}{2}
\tableofcontents
\clearpage
\pagestyle{fancy}

\section{Introduction}\label{sec:1}

Large language model (LLM) applications are shifting from single-turn question answering to agentic workflows that interleave multi-step tool use with multi-turn human--AI collaboration. Frontier models excel at planning and execution but carry steep inference costs, whereas lightweight models already handle a large share of everyday requests. Model routing aims to capture the best of both worlds by matching requests to models of suitable capability and price without modifying model weights. Yet recent independent evaluations reveal a stark gap: at matched cost, many existing routers fail to outperform random assignment between curated models~\cite{dlr2026}. This shortfall stems from five properties of production agent workloads that break the simplifying assumptions of conventional routers:

\begin{enumerate}
  \item \textbf{Complex cache billing and usage inflation.} Differentiated prefix-cache read/write rates, finite cache time-to-live (TTL) windows, and provider-specific billing tiers compound weak-model usage inflation, where weaker models consume more steps and tokens on the same task. Cost estimates based on nominal list prices or call shares thus substantially overstate actual savings.
  \item \textbf{Workload skew and delayed complexity.} Although lightweight models suffice for routine requests, the true bottlenecks of complex tasks often surface only after several steps of environment interaction, making upfront one-shot dispatch from the initial prompt unreliable.
  \item \textbf{Costly mid-task switching.} As tool-use loops accumulate long contexts, entering a model without an active prefix cache (on first entry or after TTL expiry) triggers a full cache write of the prefix, while switching back to the strong model bills all intervening context growth at its higher rate. Frequent or late switches thus incur heavy rewrite overhead.
  \item \textbf{Recurring yet shifting workloads.} Production traffic repeatedly revisits related codebases, toolsets, and workflow patterns while evolving over time. Static policies frozen after offline training cannot leverage runtime feedback, whereas repeatedly retraining router weights imposes high maintenance overhead.
  \item \textbf{Dynamic multi-turn interaction.} Real sessions unfold across multiple turns as users disclose requirements progressively, clarify ambiguities, and request rework upon errors. Single-turn benchmarks and static log replay miss both switch-induced trajectory shifts and rework costs, whereas unconstrained LLM user role-play suffers from over-compliance and premature constraint leakage that distort cross-router comparisons.
\end{enumerate}

\begin{figure}[t]
\centering
\includegraphics[width=\linewidth]{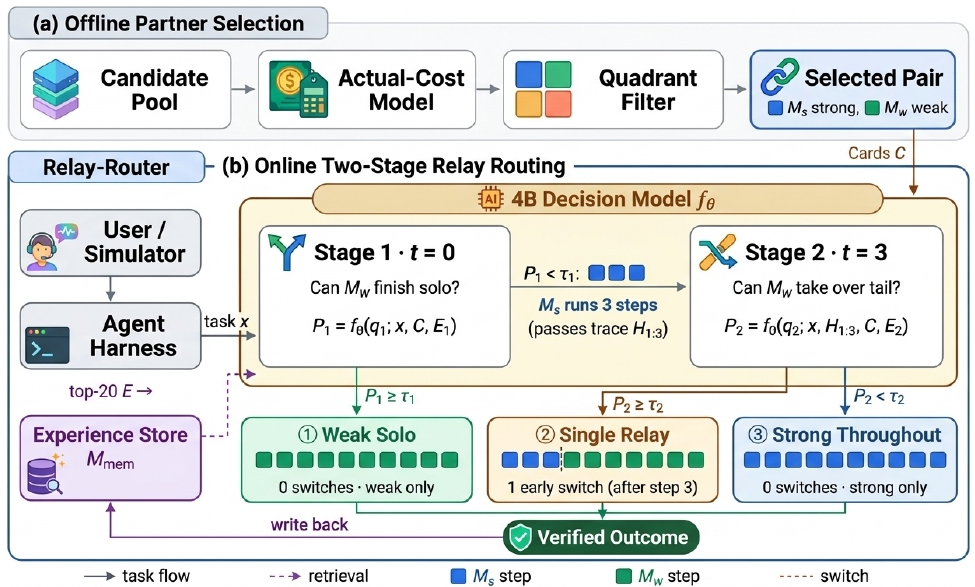}
\caption{Architecture of Relay-Router: (a) offline partner selection; (b) online two-stage relay routing with in-context experience reuse.}\label{fig:2}
\end{figure}

We present \textbf{Relay-Router}, a routing framework built around the cache economics and interaction dynamics of agentic workflows (Figure~\ref{fig:2}). Relay-Router first pairs models offline by actual inference cost under quality constraints, jointly modeling itemized prefix-cache billing and weak-model usage inflation. During execution, a fine-tuned 4B discriminative router in the Jev paradigm~\cite{jev} performs two-stage relay routing: clear routine requests go directly to the weak model, while remaining tasks run on the strong model for the first three working steps to probe the environment before the same 4B model---reused without extra training---decides from the early trajectory whether to hand off once to the weak model. Limiting each task to at most one early switch strictly bounds cache-rewrite overhead, while logging objectively verified task outcomes to an external experience store and retrieving them with explicit similarity scores lets the router adapt to recurring tasks without weight updates. Complementing the router, we build a controlled user simulator grounded in large-scale real coding sessions for fair, closed-loop multi-turn evaluation of task quality and actual cost.

We evaluate Relay-Router on TwinRouterBench$^*$, a 466-task benchmark adapted from TwinRouterBench~\cite{twinrouterbench} comprising 410 routine tasks and 56 containerized terminal tasks (Section~\ref{sec:6.1}; Figure~\ref{fig:1}). Experiments span nine settings across three cross-provider and same-family model pairs---Claude Opus 5.5 with GLM-5.3 Flash (\texttt{og}), Claude Opus 5.5 with DeepSeek V4.1 Flash (\texttt{od}), and GPT-6.1 Sol with GPT-6 Luna (\texttt{sl})---under single-turn execution, dynamic multi-turn interaction, and cross-harness multi-agent orchestration on Raven~\cite{raven2026}. Under actual cost accounting, Relay-Router matches strong-model pass rates across all settings ($-2.1\%$ to $+0.6\%$) while cutting actual inference cost by 13\%--62\% (about 42\% on average). At matched cost, it outperforms random routing in every setting ($+0.8\%$ to $+5.3\%$), achieving the highest mean net gain ($+3.0\%$ vs.\ $+2.4\%$ for the runner-up, R2-Router)---ranking first in five settings and within $0.3\%$ of the top baseline in the remaining four.

Our main contributions are threefold:
\begin{itemize}
  \item \textbf{Actual-cost modeling and partner selection.} We formulate an inference cost model capturing itemized prefix-cache billing and weak-model usage inflation, characterize cost-saving regimes across call schedules, and validate leave-one-out single-relay cost prediction on \texttt{od} complex-task logs ($+5.5\%$ aggregate cost bias). This supports a partner-selection workflow that decouples offline cost screening from quality-constrained validation.
  \item \textbf{Two-stage single-relay routing with in-context experience reuse.} Conditioned on paired model cards and retrieved pair-specific outcomes, our 4B discriminative router combines upfront offloading with a bounded three-step relay to cut routine spend while preserving complex-task pass rates. A single set of weights serves multiple model pairs, transfers directly from Stage-1 training to mid-task relay checks without additional training, and adapts to recurring tasks via an external experience store without parameter updates.
  \item \textbf{Controlled multi-turn evaluation.} Grounded in state--action transition statistics from re-annotated SWE-chat sessions, our controlled user simulator combines interface-preserving progressive task splits, pre-send guardrails, and common random numbers for fair closed-loop evaluation against eight mainstream routers across single-turn, multi-turn, and cross-harness settings.
\end{itemize}

We will release our code, TwinRouterBench$^*$ benchmark, controlled user simulator, experimental logs, and router weights.

\section{Problem Formulation and System Architecture}\label{sec:2}

An agentic workflow's inference cost depends on its full multi-step trajectory and prefix-cache state rather than the list price of an isolated call. Below, we cast agent routing as joint partner selection and policy optimization under a pass-rate constraint, show how asymmetric prefix-cache billing favors early one-way handoffs, and overview the Relay-Router architecture.

\subsection{Multi-Step Agent Routing Problem}\label{sec:2.1}

Consider a candidate pool $\mathcal{M} = \{M_1, \dots, M_L\}$ whose models vary in capability, itemized token pricing, prefix-cache rules, cache time-to-live (TTL), and tool-use behavior. Given tasks $x \sim \mathcal{D}_e$ arriving in deployment epoch $e$, executing a single- or multi-turn session with a strong--weak pair $\mathcal{M}_{\text{pair}} = (M_s, M_w)$ under routing policy $\pi$ produces a trajectory of $T = T(x; \pi)$ working steps:

\[
\xi(x; \pi) = \Big\{\big(H_{t-1},\; m_t,\; y_t,\; o_t,\; \delta_t\big)\Big\}_{t=1}^{T} ,
\]

where $t \in \{1, \dots, T\}$ indexes working model calls; $H_{t-1}$ is the public context before step $t$ (system prompt, tool schemas, disclosed user requirements, plus prior assistant outputs $y_{1:t-1}$ and tool or user observations $o_{1:t-1}$); $m_t \in \{M_w, M_s\}$ is the model invoked at step $t$; and $\delta_t$ is the wall-clock gap since step $t-1$, shaped by tool execution and user response latency. Unlike stateless single-turn QA, both the horizon $T(x; \pi)$ and future observations $o_t$ depend causally on earlier model choices.

In general, $\pi$ can choose $m_t$ at each step using the initial request, partial trajectory, paired model cards, and an external experience store $\mathcal{M}_{\text{mem}}$. In our primary cost-reduction setting, we are given a strong primary model $M_s \in \mathcal{M}$ and seek a weak partner $M_w \in \mathcal{M}$ and policy $\pi$ that minimize expected total cost---actual execution cost $C_{\text{real}}$ plus router overhead $C_{\text{dec}}$---while keeping end-to-end pass rate within $\epsilon \ge 0$ of running $M_s$ throughout:

\[
\begin{aligned}
&\min_{M_w \in \mathcal{M},\; \pi} \; \mathbb{E}_{x \sim \mathcal{D}_e} \Big[ C_{\text{real}}\big(\xi(x; \pi)\big) + C_{\text{dec}}(x; \pi) \Big] \\
&\text{s.t.} \quad \mathbb{E}_{x \sim \mathcal{D}_e}\Big[\text{Pass}\big(\xi(x; \pi)\big)\Big] \ge \mathbb{E}_{x \sim \mathcal{D}_e}\Big[\text{Pass}\big(\xi(x; M_s)\big)\Big] - \epsilon .
\end{aligned}
\]

Because our 4B discriminative router runs in a single $\sim$15\,ms forward pass, $C_{\text{dec}}$ is negligible relative to $C_{\text{real}}$. In our experiments, we set $\epsilon = 3\%$ on the 56 complex tasks by calibrating two-stage thresholds $(\tau_1, \tau_2)$ once on single-turn \texttt{dsh} (Sections~\ref{sec:4.3} and~\ref{sec:6.1}). Symmetrically, when augmenting a weak primary model with a strong partner to meet a target pass-rate floor, the objective and constraint swap roles (Section~\ref{sec:3.4}).

\subsection{Prefix-Cache Billing and Switching Cost}\label{sec:2.2}

Let $\mathbf{p}_m = (p_m^{\text{in}}, p_m^{\text{out}}, p_m^{\text{write}}, p_m^{\text{read}})$ denote model $m$'s per-token rates for uncached input, billed output, prefix-cache write, and prefix-cache read, with cache window $\text{TTL}_m$ (subscripts $s$ and $w$ denote $M_s$ and $M_w$). Along an append-only context segment without compaction or rewriting, step-$t$ input length grows as $L_{\text{in}}(t) = L_{\text{in}}(t-1) + \Delta L_{\text{new}}(t)$ from $L_{\text{in}}(0) = 0$, where $\Delta L_{\text{new}}(t)$ counts all tokens added to public history since step $t-1$ (the prior assistant reply, tool arguments, and tool or user outputs). Hidden reasoning tokens omitted from public history are excluded, newly generated outputs $N_{\text{out}}(t)$ are not cached until a subsequent input write, and any context compaction or rewrite resets prefix matching.

Under native provider billing, $L_{\text{in}}(t)$ splits into three disjoint counts---uncached input $U_t$ (e.g., prompts below minimum cacheable size or unaligned trailing blocks), cache write $W_t$, and cache read $R_t$ (with $p_m^{\text{write}} = p_m^{\text{in}}$ when no write surcharge applies)---giving step and trajectory costs:

\[
\begin{gathered}
C_{m_t}(t) = U_t\, p_{m_t}^{\text{in}} + W_t\, p_{m_t}^{\text{write}} + R_t\, p_{m_t}^{\text{read}} + N_{\text{out}}(t)\, p_{m_t}^{\text{out}},\\
U_t + W_t + R_t = L_{\text{in}}(t),
\qquad C_{\text{real}}(\xi) = \sum_{t=1}^{T} C_{m_t}(t) + C_{\text{aux}} ,
\end{gathered}
\]

where $C_{\text{aux}}$ covers lightweight auxiliary calls excluded from working steps (Section~\ref{sec:2.3}). All live runs and Section~\ref{sec:6} evaluations use this exact four-tier formula. For closed-form analysis and offline cost extrapolation in Section~\ref{sec:3}, we abstract away block-alignment and minimum-length effects and assume each model retains the prefix cache from its latest call. Let $t_{\text{prev}}(m_t) < t$ be the most recent step invoking $m_t$, with cached length $L_{\text{cache}}(m_t, t-1) = L_{\text{in}}(t_{\text{prev}}(m_t))$ ($0$ on first use) and elapsed interval $\delta_{m_t}(t) = \sum_{j = t_{\text{prev}}(m_t) + 1}^{t} \delta_j$. Let $\eta_t \in \{0, 1\}$ indicate an active cache ($\eta_t = 1$ iff the prefix is unaltered, $m_t$ was called previously, $\delta_{m_t}(t) \le \text{TTL}_{m_t}$, and the provider's cache lookback limit holds). Setting $L_{\text{hit}}(t) = \eta_t\, L_{\text{cache}}(m_t, t-1)$ and billing all cache misses at $p_{m_t}^{\text{write}}$ ($U_t = 0$, $R_t = L_{\text{hit}}(t)$, $W_t = L_{\text{in}}(t) - L_{\text{hit}}(t)$) simplifies step cost to:

\[
C_{m_t}(t) = L_{\text{hit}}(t)\, p_{m_t}^{\text{read}} + \big(L_{\text{in}}(t) - L_{\text{hit}}(t)\big)\, p_{m_t}^{\text{write}} + N_{\text{out}}(t)\, p_{m_t}^{\text{out}} .
\]

Thus, consecutive calls to a model with an active cache write only newly appended tokens; revisiting a model whose earlier cache remains valid reuses its old prefix while writing all intervening additions; and calling a model on cold start or after TTL or lookback expiry ($\eta_t = 0$) writes the entire prefix. Relative to keeping a continuous active cache on $m_t$ ($L_{\text{hit}}(t) = L_{\text{in}}(t-1)$), a cold or expired entry at step $t$ incurs an immediate rewrite surcharge of:

\[
\Delta C_{\text{switch}}(t) = L_{\text{in}}(t-1)\,\big(p_{m_t}^{\text{write}} - p_{m_t}^{\text{read}}\big) .
\]

Crucially, switching cost is directionally asymmetric. Because strong--weak write--read spreads typically satisfy $h_s = p_s^{\text{write}} - p_s^{\text{read}} \gg h_w = p_w^{\text{write}} - p_w^{\text{read}}$, handing off early from $M_s$ to $M_w$ pays the small spread $h_w$ on a short prefix $L_{\text{in}}(t-1)$ while sparing $M_s$ from writing long trailing contexts---earning a tail write saving $E_{\text{tail}} = h_s(L_T - K_s)$, where $L_T$ is the final input length and $K_s$ is the prefix length at $M_s$'s last call (Section~\ref{sec:3.1}). Conversely, switching back to $M_s$---even with an active cache---bills all intervening weak-model context growth at the high write rate $p_s^{\text{write}}$ (eroding $E_{\text{tail}}$; Figure~\ref{fig:costspace}), and repeated alternation stretches the step and time gaps $\delta_s(t)$ between strong calls until lookback or TTL limits force a full rewrite of $L_{\text{in}}(t)$ at $p_s^{\text{write}}$.

Switching should therefore be early, one-way, and free of return calls to $M_s$: this preserves $E_{\text{tail}}$, keeps trailing steps on $M_w$'s cheaper cache, and prevents early weak-model mistakes from corrupting context (Section~\ref{sec:4.1}). Accordingly, we restrict $\pi$ to three task-level routes decided at arrival ($t = 0$) and after $k = 3$ strong working steps:

\[
r(x; \pi) \in \big\{\,\text{Route 1: Weak Solo},\;\; \text{Route 2: Single Relay (after $k$ strong steps)},\;\; \text{Route 3: Strong Throughout}\,\big\} .
\]

Route~1 sets $m_t = M_w$ for all $t$, Route~3 sets $m_t = M_s$ for all $t$, and Route~2 sets $m_t = M_s$ for $t \le k$ and $m_t = M_w$ for $t > k$, guaranteeing at most one strong-to-weak switch per task.

\subsection{Relay-Router Architecture}\label{sec:2.3}

Relay-Router pairs an offline partner-selection pipeline with an online relay proxy (Figure~\ref{fig:2}), evaluated in interactive settings via a controlled user simulator.

\paragraph{Offline Partner Selection.}
Using our actual-cost model, the offline pipeline quantifies candidate pairs' cost-saving regimes, estimates offloadable task shares from joint pass/fail outcomes on a profiling set to select a quality-preserving partner, and compiles paired model cards $\mathcal{C}=(\mathcal{C}_s, \mathcal{C}_w)$ with model roles and itemized prices for the online router (Figure~\ref{fig:2}a; Section~\ref{sec:3}).

\paragraph{Online Relay Proxy.}
Deployed as an OpenAI-compatible proxy between the agent harness and model endpoints, Relay-Router requires no changes to host framework code (Figure~\ref{fig:2}b; Section~\ref{sec:4}). Each task proceeds through up to two routing checks:
\begin{enumerate}
  \item \textbf{Stage-1 upfront offloading ($t = 0$).} Conditioned on $\mathcal{C}$ and similar historical outcomes retrieved from $\mathcal{M}_{\text{mem}}$, the 4B router predicts the probability $P_1$ that $M_w$ can solve the task solo. If $P_1 \ge \tau_1$, the task takes Route~1 on $M_w$.
  \item \textbf{Initial strong execution.} If $P_1 < \tau_1$, $M_s$ executes the first $k = 3$ working steps. Every non-auxiliary call from the main agent or sub-agents counts as one working step; lightweight auxiliary calls (e.g., title generation, with $\le 1$ tool and output cap $\le 1{,}024$ tokens) go directly to $M_w$ without counting toward steps or triggering routing, and are billed under $C_{\text{aux}}$.
  \item \textbf{Stage-2 early relay ($t = k$).} Tasks finishing within 3 steps complete naturally on $M_s$. Otherwise, the same 4B router inspects the 3-step trajectory and outputs relay probability $P_2$: if $P_2 \ge \tau_2$, execution hands off once to $M_w$ from step 4 onward (Route~2); else $M_s$ finishes the task (Route~3).
\end{enumerate}
All working calls within a task run share the chosen route. In multi-turn sessions, the initial 3 working steps accumulate across turns without resetting at user boundaries, locking in the route early for the rest of the session. Verified task outcomes are written back to $\mathcal{M}_{\text{mem}}$, enabling adaptation to recurring requests without weight updates (causal retrieval in our benchmark is detailed in Section~\ref{sec:6.1}; runtime caching, fallbacks, and local serving appear in Appendix~\ref{app:A.3}).

\paragraph{Closed-Loop Multi-Turn Evaluation.}
For interactive workloads, a controlled user simulator grounded in real coding-session statistics interacts dynamically with the agent under strict disclosure guardrails, capturing trajectory shifts, rework turns, and their cache-billed inference costs in a single closed loop (Section~\ref{sec:5}).

\section{Actual-Cost Modeling and Partner Selection}\label{sec:3}

Pairing a primary model with a candidate partner comes down to two questions: under prefix-cache billing and weak-model usage inflation, across what task regimes does the pair actually cut cost, and can it do so without sacrificing pass rates? Neither follows from nominal list-price ratios or standalone pass rates alone (see Appendix~\ref{app:C} for full derivations).

\subsection{Itemized Cache Pricing and Break-Even}\label{sec:3.1}

Nominal list-price ratios poorly reflect actual inference cost ratios. Across all 466 single-turn \texttt{dsh} tasks, \texttt{og}'s weak-to-strong actual cost ratio is 6\%---roughly $24\times$ its input list-price ratio (0.25\%)---whereas \texttt{sl}'s is comparable to its list ratio (Table~\ref{tab:2}; baselines in Section~\ref{sec:6.2}). Three factors drive this gap: (i) uncached input, output, cache writes, and cache reads carry separate rates, and long-context traffic is dominated by cache reads where a weak model's discount can be much narrower; (ii) provider-specific billing rules and cache TTLs trigger full-prefix rewrites upon expiry; and (iii) weaker models consume more steps and longer contexts on the same task (usage inflation).

\begin{table}[htbp]
\centering
\caption{Nominal list-price ratios vs.\ actual inference cost ratios across the three model pairs (weak / strong).}\label{tab:2}
\small
\renewcommand{\arraystretch}{1.18}
\begin{tabularx}{\linewidth}{>{\hsize=1.320\hsize\raggedright\arraybackslash}X>{\hsize=0.840\hsize\centering\arraybackslash}X>{\hsize=0.840\hsize\centering\arraybackslash}X}
\toprule[1.0pt]
\textbf{Model Pair (Strong / Weak)} & \textbf{List-Price Ratio\newline Input / Output} & \textbf{Actual Cost Ratio\newline Single-Turn \texttt{dsh} (466 Tasks)} \\
\midrule
\texttt{og}: Claude Opus 5.5 / GLM-5.3 Flash & 0.25\% / 0.9\% & 6\% \\
\texttt{od}: Claude Opus 5.5 / DeepSeek V4.1 Flash & 7.5\% / 6.0\% & 9\% \\
\texttt{sl}: GPT-6.1 Sol / GPT-6 Luna & 5.0\% / 5.0\% & 5\% \\
\bottomrule[1.0pt]
\end{tabularx}
\par\vspace{3pt}{\footnotesize\tablenotestyle Note: Actual cost ratio $=$ total actual cost of Weak Solo $\div$ total actual cost of Strong Throughout.\par}
\end{table}

To isolate pricing structure from trajectory shifts, consider first a fixed append-only trajectory under ideal prefix reuse---cold start on each model's first call and full prefix reuse on revisits, with no TTL expiry, eviction, or lookback overflow. Let $X_w$ and $Z_w$ be the cumulative input and billed output tokens served by $M_w$, $K_w$ and $K_s$ be the prefix lengths at the final calls of $M_w$ and $M_s$ ($0$ if uncalled), and $L_T \ge K_s$ be the final step's input length, so cumulative cache writes for model $m$ telescope to $K_m$. With write--read spread $h_m = p_m^{\text{write}} - p_m^{\text{read}}$ and strong-model tail write saving $E_{\text{tail}} = h_s(L_T - K_s)$, net cost savings over Strong Throughout equal:

\[
G_w = (p_s^{\text{read}} - p_w^{\text{read}})\,X_w + (p_s^{\text{out}} - p_w^{\text{out}})\,Z_w - h_w K_w + \underbrace{h_s\,(L_T - K_s)}_{E_{\text{tail}}} .
\]

When $M_w$ is invoked ($K_w > 0$), let $N_{\text{eff}} = X_w / K_w \ge 1$ be the mean weak-cache reuse factor, $\theta = Z_w / X_w$ the output-to-input ratio, and $\alpha = (p_s^{\text{read}} - p_w^{\text{read}}) + (p_s^{\text{out}} - p_w^{\text{out}})\,\theta$ the effective price spread per weak input token. Break-even then requires:

\[
G_w = K_w\,\big(N_{\text{eff}}\,\alpha - h_w\big) + E_{\text{tail}} \;\ge\; 0 .
\]

Three implications follow (derivations of the tail-free bound $G_w^{\text{base}}$, $h_w$ case splits, and read-inversion threshold $\theta_0$ appear in Appendix~\ref{app:C.1}). First, a strong-then-weak single relay earns a strictly positive tail write saving $E_{\text{tail}} > 0$ whenever $h_s > 0$ and $K_s < L_T$. Second, if $p_w^{\text{write}} \le p_s^{\text{read}}$ and $p_w^{\text{out}} \le p_s^{\text{out}}$---so writing $M_w$'s cache costs no more per token than reading $M_s$'s---no weak-call share can exceed Strong Throughout cost. Third, under read-price inversion ($p_w^{\text{read}} > p_s^{\text{read}}$) without tail savings, net savings arise only if $M_w$ has cheaper output and $\theta$ exceeds $\theta_0 = (p_w^{\text{read}} - p_s^{\text{read}})/(p_s^{\text{out}} - p_w^{\text{out}})$. Actual cost is therefore governed jointly by read, write, and output tiers rather than any single list price.

\subsection{Modeling Weak-Model Usage Inflation}\label{sec:3.2}

In live execution, delegating steps to a weaker model also stretches the trajectory. At the Weak Solo and Strong Throughout endpoints under matched task weights, the endpoint cost ratio factors into $\rho_{\text{eff}}(w, s) = \bar{C}_w / \bar{C}_s = \lambda_N \cdot (c_w^{\text{call}} / c_s^{\text{call}})$, combining the call-count ratio $\lambda_N = N_w / N_s$ with the mean per-call cost ratio; endpoint ratios alone, however, leave intermediate mixed trajectories undetermined. Following Section~\ref{sec:2.1}, let $\xi_0$ be the Strong Throughout trajectory and $\xi_R$ a mixed trajectory with actual cost $C_R(\xi_R)$. Letting $C_s(\xi_R)$ denote the counterfactual cost of billing $\xi_R$'s exact input--output length sequence under continuous $M_s$ caching, the cost pressure relative to Strong Throughout decomposes as:

\[
\kappa = \frac{C_R(\xi_R)}{C_s(\xi_0)} = \underbrace{\frac{C_s(\xi_R)}{C_s(\xi_0)}}_{\Gamma} \cdot \underbrace{\frac{C_R(\xi_R)}{C_s(\xi_R)}}_{1 - \sigma} = \Gamma\,(1 - \sigma), \qquad \sigma = \frac{C_s(\xi_R) - C_R(\xi_R)}{C_s(\xi_R)} ,
\]

where $\kappa < 1$ indicates net savings, $\Gamma$ measures trajectory inflation priced on $M_s$, and $\sigma$ captures same-trajectory unit-price savings. Making this identity predictive \emph{ex ante} requires only four dimensionless inflation factors and one token scale $O_s$ (Table~\ref{tab:factors}), all calibrated from standalone single-model logs and reusable across candidate pairs without running mixed baselines per pair.

\begin{table}[htbp]
\centering
\caption{Dimensionless usage-inflation factors and the absolute token scale.}\label{tab:factors}
\small
\renewcommand{\arraystretch}{1.18}
\begin{tabularx}{\linewidth}{>{\hsize=0.700\hsize\raggedright\arraybackslash}X>{\hsize=0.900\hsize\raggedright\arraybackslash}X>{\hsize=1.400\hsize\raggedright\arraybackslash}X}
\toprule[1.0pt]
\textbf{Parameter} & \textbf{Definition} & \textbf{Meaning} \\
\midrule
$\lambda_N$ & $N_w / N_s$ & Weak Solo vs.\ Strong Throughout mean call-count ratio on a shared task set \\
$\lambda_O$ & $O_w / O_s$ & Weak vs.\ strong mean billed output tokens per call \\
$\lambda_\Delta$ & $\Delta_w / \Delta_s$ & Weak vs.\ strong mean public context increment per step \\
$g_s$ & $\Delta_s / O_s$ & Strong-model context increment per billed output token \\
$O_s$ & Token scale & Strong-model mean billed output per call, recovering $\Delta_s = g_s O_s$ \\
\bottomrule[1.0pt]
\end{tabularx}
\par\vspace{3pt}{\footnotesize\tablenotestyle Note: Dimensionless factors govern relative scaling, while $O_s$ recovers dollar costs and context ceilings. Because tool outputs and hidden reasoning tokens decouple input growth from billed output, context increments and billed outputs are measured separately without assuming $\lambda_O = \lambda_\Delta$ or $g_s = 1$.\par}
\end{table}

Given initial prompt length $L_0$, reference strong call count $N_0$, and target weak-call share $q$, our model interpolates total calls $\widehat N$ under constant per-step progress, discretizes integer counts $(n_s, n_w)$, and rolls context length and billed output forward so that weak-model context growth propagates to later steps. Applying Section~\ref{sec:2.2}'s prefix-reuse model and provider lookback limits yields $\kappa$ (see Appendices~\ref{app:C.2} and~\ref{app:C.4} for recurrences and validation rules), allowing offline comparison between uniform interleaving (a stress-test baseline with periodic returns to $M_s$) and single relay (strong steps upfront, never returning to $M_s$).

\subsection{Cost-Saving Space Across Call Schedules}\label{sec:3.3}

\paragraph{Cost-Saving Area and Volume Metrics.}
Because $\kappa(N_0, q)$ defines a 2D surface over horizon $N_0$ and weak share $q$, we summarize saving potential by scanning $\mathcal{G} = \{1, \dots, N_{\max}\} \times [0, q_{\max}]$ under fixed $L_0$ and context ceiling $H = 10^6$, with $N_{\max} = \lfloor (H - L_0)/\Delta_s \rfloor + 1$ and $\mu(\mathcal{G}) = N_{\max} q_{\max}$. Over the feasible subset $\mathcal{F} \subseteq \mathcal{G}$ satisfying context and strong-revisit cache limits, we define the cost-saving area fraction $A$ (regime breadth) and cost-saving volume $V$ (depth-weighted breadth):

\[
A = \frac{1}{\mu(\mathcal{G})} \sum_{N_0=1}^{N_{\max}} \int_0^{q_{\max}} \mathbb{I}_{\mathcal{F}}\,\mathbb{I}_{\kappa < 1}\,dq ,
\qquad
V = \frac{1}{\mu(\mathcal{G})} \sum_{N_0=1}^{N_{\max}} \int_0^{q_{\max}} \mathbb{I}_{\mathcal{F}}\,\max(0,\, 1 - \kappa)\,dq .
\]

Here $0 \le V \le A$, with infeasible points contributing zero; $(A, V)$ screen weak partners for a fixed $M_s$, $L_0$, and schedule rather than ranking across different strong models (see Appendices~\ref{app:C.2}--\ref{app:C.3} for $q_{\max} = 8/9$ and scope limits).

\begin{figure}[htbp]
\centering
\includegraphics[width=\linewidth]{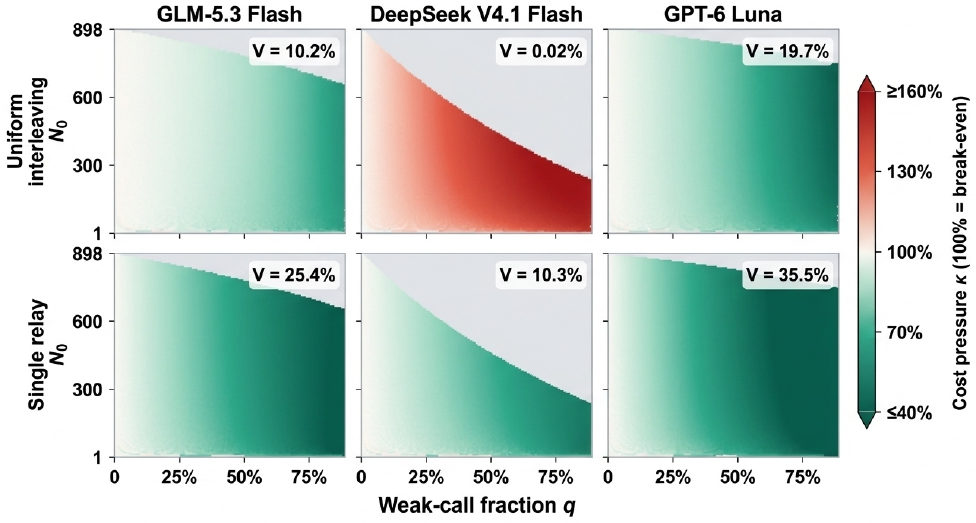}
\caption{Offline predicted cost pressure $\kappa$ under uniform interleaving vs.\ single relay. Green indicates net savings ($\kappa < 1$), red indicates cost overruns ($\kappa > 1$), and gray marks infeasible regions.}\label{fig:costspace}
\end{figure}

\paragraph{Call-Schedule Sensitivity.}
On a 52-task tool-use calibration set with Claude Opus 5.5 as $M_s$ and shared single-model parameters (Table~\ref{tab:candidates}, Appendix~\ref{app:C.3}), switching from uniform interleaving to single relay substantially expands $V$ across all three weak candidates while preserving their rank order (Figure~\ref{fig:costspace}).

DeepSeek V4.1 Flash has almost no saving region under uniform interleaving ($A = 0.096\%$, $V = 0.0189\%$), yet reaches $A = 56.48\%$ and $V = 10.33\%$ under single relay; GLM-5.3 Flash and GPT-6 Luna likewise expand saving volume by $2.5\times$ and $1.8\times$ ($10.23\% \to 25.36\%$ and $19.74\% \to 35.46\%$) at stable area fractions ($85.29\% \to 86.78\%$ and $91.19\% \to 91.68\%$). Single relay achieves this by keeping strong calls on short initial prefixes, eliminating trailing strong-cache writes, and---when $\lambda_\Delta > 1$, as for DeepSeek---deferring larger context increments to later steps (Appendix~\ref{app:C.3}). Fixing the handoff at $k = 3$ (Route~2) slices the 2D surface into a 1D curve (Figure~\ref{fig:costspace_fixed3}, Appendix~\ref{app:C.3}) on which all three candidates stay below $\kappa = 1$ up to their feasible horizons ($N_0 = 714$ for Luna, $605$ for GLM, and $182$ for DeepSeek). Candidates intended for single relay should therefore not be pruned using interleaved cost spaces. Moreover, cost-saving volume ranks candidates inversely to standalone quality (Luna $37.7\%$, GLM $48.9\%$, DeepSeek $67.4\%$, vs.\ Opus $79.3\%$), underscoring why partner selection must enforce pass-rate constraints.

\paragraph{Conditional Validation on \texttt{od} Single Relay.}
Across the 51 \texttt{od} complex tasks in Section~\ref{sec:6.1} where all three routes terminated normally, we evaluate offline cost extrapolation via leave-one-out cross-validation: each fold calibrates inflation factors on standalone logs from the remaining 50 tasks and predicts single-relay cost on the held-out task from its Strong Throughout $(N_0, L_0)$ alone (Appendix~\ref{app:C.3}). Aggregate \emph{ex ante} predicted cost lies within $+5.5\%$ of measured spend repriced under a unified price schedule, despite a $+26.1\%$ call-count overestimate (with partial cross-task cancellation; median per-task absolute relative cost error is $22.5\%$; Table~\ref{tab:od_validation}).

\begin{table}[htbp]
\centering
\caption{Leave-one-out cost prediction bias across 51 \texttt{od} complex tasks.}\label{tab:od_validation}
\small
\renewcommand{\arraystretch}{1.18}
\begin{tabularx}{\linewidth}{Xr}
\toprule[1.0pt]
\textbf{Evaluated Quantity (51-Task Aggregate)} & \textbf{Predicted vs.\ Measured Bias} \\
\midrule
Strong Throughout reference cost & $-0.5\%$ \\
Single relay: call count & $+26.1\%$ \\
Single relay: full \emph{ex ante} extrapolated cost & $+5.5\%$ \\
Single relay: conditional cost given realized calls (diagnostic) & $+3.6\%$ \\
\bottomrule[1.0pt]
\end{tabularx}
\end{table}

\subsection{Quadrant-Based Selection Workflow}\label{sec:3.4}

Whereas cost space measures theoretical saving margins on a reference grid, realized expenditure in a three-route system depends on what share of traffic can be safely offloaded or relayed. On a profiling set $\mathcal{D}_{\text{prof}}$, joint outcomes partition into four disjoint quadrants: jointly solvable $\Omega_{++}$ (both models succeed solo, suited to Route~1), strong-only success $\Omega_{+-}$ (split into $\Omega_{+-}^{\text{relay}}$, solvable via Route~2 after three strong steps, and $\Omega_{+-}^{\text{strict}}$, requiring Route~3), weak-only success $\Omega_{-+}$, and joint failure $\Omega_{--}$ (where $M_s$ adds cost without gain). Let $C_s(x)$, $C_\pi(x)$, and $C_{\text{dec}}(x)$ denote the Strong Throughout, routed, and decision costs on task $x$. Subject to the pass-rate constraint $\overline{\text{Pass}}(\pi) \ge \overline{\text{Pass}}(M_s) - \epsilon$, expected net savings decompose across quadrants as:

\[
\begin{gathered}
\Delta \mathcal{B}(\pi) = \mathbb{E}_x\big[C_s(x) - C_\pi(x)\big] - \mathbb{E}_x\big[C_{\text{dec}}(x)\big],\\
\mathbb{E}_x\big[C_s(x) - C_\pi(x)\big] = \sum_{z \in \{++, +-, -+, --\}} P(\Omega_z)\,\mathbb{E}\big[C_s(x) - C_\pi(x) \mid x \in \Omega_z\big] .
\end{gathered}
\]

This explains why reference cost-space rankings can diverge from realized system savings: $(A, V)$ integrate uniformly over $(N_0, q)$, whereas live savings weight quadrants by traffic shares $P(\Omega_z)$ under quality-constrained routing. For example, GLM spans a larger reference cost space than DeepSeek in Table~\ref{tab:candidates}, yet DeepSeek's much higher competence on complex terminal tasks lets \texttt{od} achieve lower actual relative costs than \texttt{og} across every regime in Section~\ref{sec:6} (Section~\ref{sec:6.3}; \texttt{sl} uses Sol rather than Opus as $M_s$ and is not directly comparable to Table~\ref{tab:candidates}).

Our selection workflow therefore decouples offline cost screening from quality-constrained validation (logging protocols and error bounds appear in Appendix~\ref{app:C.4}). For cost reduction, we filter for candidate configurations meeting $\overline{\text{Pass}}(\pi) \ge \overline{\text{Pass}}(M_s) - \epsilon$ ($\epsilon = 3\%$ in Section~\ref{sec:6.1}) and pick the feasible weak partner maximizing $\Delta \mathcal{B}(\pi)$; symmetrically, for quality assurance, we filter for strong partners clearing a target pass-rate floor and minimize incremental cost.

\section{Two-Stage Relay Routing}\label{sec:4}

\subsection{Design Principles}\label{sec:4.1}

\begin{figure}[htbp]
\centering
\includegraphics[width=\linewidth]{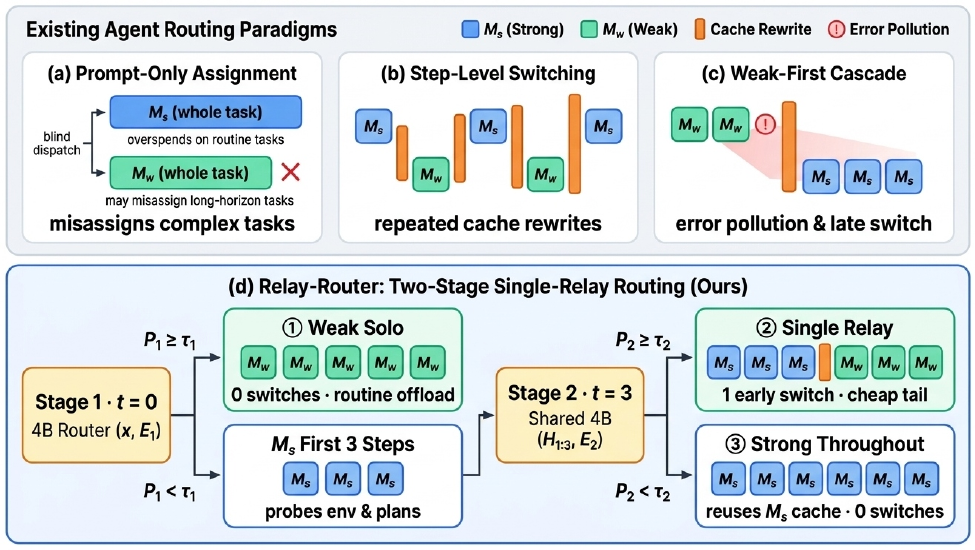}
\caption{Existing agent routing paradigms (a--c) vs.\ Relay-Router's two-stage single-relay workflow (d).}\label{fig:3}
\end{figure}

Delayed task bottlenecks, costly mid-task cache rewrites, and recurring workloads expose clear limitations in existing routing paradigms (Figure~\ref{fig:3}a--c). Prompt-only upfront dispatch struggles to separate routine requests from long-horizon tasks whose bottlenecks emerge only during execution; step-level switching repeatedly incurs prefix-cache rewrite charges; and weak-first cascades pay upfront for exploratory weak-model turns while saddling an escalated strong model with flawed prior reasoning or persistent environment side effects~\cite{swerouter}. Relay-Router addresses these trade-offs through four design principles (Figure~\ref{fig:3}d; see Section~\ref{sec:7.2} for detailed comparisons):

\begin{enumerate}
  \item \textbf{Task-level routing with at most one switch.} Because prefix-rewrite cost scales linearly with context length (Section~\ref{sec:2.2}), limiting each task to at most one strong-to-weak switch strictly bounds cache-rewrite overhead.
  \item \textbf{Two-stage division of labor.} Clear routine requests go directly to $M_w$ at $t=0$. Remaining tasks run on $M_s$ for the first three working steps---avoiding early weak-model context pollution, keeping the prefix short at handoff, and surfacing runtime signals absent from the initial prompt~\cite{swerouter,whoseturn}.
  \item \textbf{Pair-specific competence modeling.} Lightweight models vary in tool-use reliability, and successful mid-task handoffs depend jointly on $M_s$'s initial plan and $M_w$'s follow-through. We therefore model the active $(M_s, M_w)$ pair's empirical competence on related tasks rather than relying on model-agnostic difficulty scores or static leaderboard averages~\cite{sakana}.
  \item \textbf{Parameter-free experience reuse.} Retrieving past outcomes of the active model pair as in-context priors lets the router adapt to recurring tasks without updating model weights.
\end{enumerate}

\subsection{Relay Routing Workflow}\label{sec:4.2}

Relay-Router uses a single 4B discriminative router $f_{\theta}$ to evaluate binary queries $q_1$ and $q_2$ at two fixed points, assigning each task to one of three disjoint execution routes (Figures~\ref{fig:2}b and~\ref{fig:3}d).

\paragraph{Stage-1 Upfront Offloading ($t=0$).}
Before invoking any execution agent, $f_{\theta}$ takes the Stage-1 query $q_1$ (\emph{can $M_w$ finish solo?}), initial request $x$, paired model cards $\mathcal{C}=(\mathcal{C}_s, \mathcal{C}_w)$, and retrieved pair-specific outcomes $\mathcal{E}_1$, outputting $P_1 = f_{\theta}(q_1; x, \mathcal{C}, \mathcal{E}_1)$ in a single forward pass. If $P_1 \ge \tau_1$, the task takes \textbf{Route~1 (Weak Solo)} and runs entirely on $M_w$ with zero switches.

\paragraph{Stage-2 Early Relay ($t=k$).}
If $P_1 < \tau_1$, $M_s$ executes the first $k=3$ working steps (step-counting rules in Section~\ref{sec:2.3}) to probe the environment and establish a plan. Tasks finishing within $k$ steps return immediately. Otherwise, after step $k$, $f_{\theta}$ evaluates $q_2$ (\emph{can $M_w$ take over the tail?}) given $x$, the $k$-step trajectory $H_{1:k}$ (assistant replies, tool calls, and environment outputs), $\mathcal{C}$, and pair-specific three-route handoff outcomes $\mathcal{E}_2$, producing $P_2 = f_{\theta}(q_2; x, H_{1:k}, \mathcal{C}, \mathcal{E}_2)$:
\begin{itemize}
  \item \textbf{Route~2 (Single Relay).} If $P_2 \ge \tau_2$, execution hands off once at step $k+1$ to $M_w$, which completes tool execution, verification, and wrap-up atop $M_s$'s initial plan. The single cache rewrite spans only the short $k$-step prefix, after which $M_w$ hits its own prefix cache on all remaining steps.
  \item \textbf{Route~3 (Strong Throughout).} If $P_2 < \tau_2$, $M_s$ continues to completion while reusing its existing prefix cache, incurring zero switches.
\end{itemize}

Because tasks retained past Stage~1 already require $M_s$ upfront, checking for relay at step $k$ adds zero exploratory overhead. Formally, this instantiates the general policy $\pi$ of Section~\ref{sec:2.1} under strict timing and one-way switching constraints: routing checks occur only at $t=0$ and $t=k$, with at most one switch at step $k+1$.

\subsection{Routing Decision Model}\label{sec:4.3}

Jev-style discriminative decision models~\cite{jev} fit low-latency binary routing naturally: instead of autoregressively generating rationales, they score binary choices in a single forward pass. Specifically, we read the \texttt{Yes}/\texttt{No} token logits to compute $\hat{p} = \mathrm{sigmoid}(z_{\text{Yes}} - z_{\text{No}})$, yielding continuous probabilities suited to threshold calibration at millisecond latency. Because Jev is closed-source and cannot be fine-tuned, we build on the open-weight \texttt{StartLux-Decision-v1-4B}~\cite{startlux}---a 4B model pretrained for calibrated discrete judgments ($\sim$15\,ms per query)---and adapt it via LoRA with three design choices.

\paragraph{Paired Model Cards and Pair-Specific Outcomes.}
We represent the active model pair through two complementary in-context inputs (Appendix~\ref{app:A}): (i) paired model cards $\mathcal{C}=(\mathcal{C}_s, \mathcal{C}_w)$ specifying public model roles, itemized prices, price ratios, and general small-model traits (excluding benchmark scores); and (ii) retrieved pair-specific outcomes providing task-level competence priors---standalone strong and weak pass rates in $\mathcal{E}_1$ for Stage~1, and three-route outcomes (Weak Solo, Single Relay, Strong Throughout) in $\mathcal{E}_2$ for Stage~2 (Section~\ref{sec:4.4}; Appendix~\ref{app:A.1}). Keeping pair identity entirely in context lets a single set of 4B weights serve multiple model pairs (trained jointly across \texttt{og}, \texttt{od}, and \texttt{sl}; Appendix~\ref{app:A.2}).

\paragraph{Soft-Label Supervision and Mixed-Input Training.}
We fine-tune $f_{\theta}$ on offline training tasks using multi-run empirical pass rates as soft targets rather than noisy single-rollout $0/1$ labels. Retrieved outcomes are included in 50\% of training instances and dropped in the other 50\%, training $f_{\theta}$ both to judge cold-start prompts standalone and to leverage historical priors when available.

\paragraph{Cross-Stage Weight Reuse and Threshold Calibration.}
We fine-tune $f_{\theta}$ solely on Stage-1 queries ($q_1$) and reuse the same weights without extra training for Stage-2 relay checks ($q_2$) conditioned on $H_{1:k}$ and $\mathcal{E}_2$. For each pair, we calibrate $(\tau_1, \tau_2)$ once on single-turn \texttt{dsh} to minimize actual cost under Section~\ref{sec:2.1}'s pass-rate constraint, then transfer the thresholds unchanged to multi-turn and cross-harness evaluations (Section~\ref{sec:6.1}).

\subsection{In-Context Experience Reuse}\label{sec:4.4}

Relay-Router maintains an external experience store $\mathcal{M}_{\text{mem}}$ to adapt to recurring tasks and workload shifts without retraining (bottom-left loop in Figure~\ref{fig:2}b).

Initialized from offline runs at cold start, $\mathcal{M}_{\text{mem}}$ indexes requests with \texttt{Qwen3-Embedding-0.6B}~\cite{qwenemb}. At Stage~1, the router retrieves the top-20 cosine-similar entries from the active pair's store (excluding exact text matches) to form $\mathcal{E}_1$, each pairing a request excerpt and brief outcome summary with its explicit cosine similarity score; Stage~2 supplies three-route handoff outcomes $\mathcal{E}_2$ from development-set terminal tasks (Appendix~\ref{app:A.1}). Including explicit similarity scores allows $f_{\theta}$ to rely on its parametric judgment when neighbors are distant while weighting historical outcomes heavily when closely related tasks recur. During continual deployment, objectively verified outcomes can be written back to $\mathcal{M}_{\text{mem}}$, supplying high-similarity priors for recurring traffic without weight updates (see Section~\ref{sec:6.1} and Appendix~\ref{app:A.1} for our benchmark's causal retrieval protocol).

\section{Controlled Multi-Turn User Simulator}\label{sec:5}

Evaluating model routers in dynamic multi-turn collaboration requires realistic yet tightly controlled user feedback. Following the classical separation of dialogue policy and surface realization in task-oriented simulation~\cite{schatzmann2007agenda}, we build a data-driven controlled user simulator (Figure~\ref{fig:5}) that decouples high-level action sampling---governed by empirical coding-session statistics---from reply generation strictly bounded by disclosed task specifications.

\subsection{Multi-Turn Evaluation Challenges and Design Criteria}\label{sec:5.1}

Single-turn benchmarks present the full task specification upfront, unlike real workflows where users disclose requirements progressively, clarify ambiguities mid-course, and request rework when errors arise~\cite{vijayvargiya2026ambigswe,baumann2026swechat}. In multi-turn sessions, switching models changes not only the immediate reply but also downstream trajectories: misunderstandings or tool errors from a weaker model trigger extra clarification and rework turns that compound context length and actual cost. Existing multi-turn evaluation protocols follow two main approaches, each with structural flaws:

\begin{itemize}
  \item \textbf{Static log replay.} Fixed multi-turn benchmarks~\cite{zheng2023judging,mtrag} and transcript replay feed preset user prompts regardless of intermediate agent outputs. Such off-policy replay breaks the causal loop between agent behavior and user feedback~\cite{cheng2026amemgym}: once model switching alters an agent reply, scripted follow-ups drift out of sync with the active context while missing the rework costs that weak-model errors would trigger live.
  \item \textbf{Prompt-constrained LLM role-play.} Interactive benchmarks commonly prompt general-purpose LLMs to role-play users~\cite{yao2025taubench,barres2026tau2bench,vijayvargiya2026ambigswe}. Yet assistant-aligned LLMs systematically over-comply and drift from human behavior when simulating users~\cite{naous2026flipping,seshadri2026lost,zhou2026sim2real}, distorting---and sometimes inflating---measured pass rates. Worse, unconstrained LLM proxies frequently leak hidden constraints before the agent asks~\cite{jain2026userproxybench}, breaching intended disclosure boundaries.
\end{itemize}

Faithful multi-turn routing evaluation therefore requires three core criteria (Table~\ref{tab:4}): (i) \textbf{behavioral fidelity}, matching human state-conditioned action distributions~\cite{dou2025simulatorarena,zhou2026sim2real,wu2026humanlm}; (ii) \textbf{capability discriminability}, enforcing strict disclosure boundaries without leaking test hints or shifting task difficulty so capability rankings remain consistent with single-turn and human evaluations~\cite{dou2025simulatorarena,jain2026userproxybench}; and (iii) \textbf{cross-policy fairness}, avoiding simulator self-preference bias~\cite{panickssery2024llm} while synchronizing user-side randomness across competing routers via Common Random Numbers (CRN)~\cite{law2015simulation}.

\begin{table}[htbp]
\centering
\caption{Design criteria and corresponding mechanisms of the controlled user simulator.}\label{tab:4}
\small
\renewcommand{\arraystretch}{1.18}
\begin{tabularx}{\linewidth}{>{\hsize=0.48\hsize\raggedright\arraybackslash}X>{\hsize=1.52\hsize\raggedright\arraybackslash}X}
\toprule[1.0pt]
\textbf{Design Criterion} & \textbf{Implementation Mechanism} \\
\midrule
Behavioral Fidelity & Estimate empirical state--action transitions $\hat{P}(a \mid s)$ from denoised, re-annotated coding sessions and sample high-level actions decoupled from surface text generation \\
Capability Discriminability & Interface-preserving progressive task splits; replies restricted to disclosed verbatim slices and visible history, gated by a pre-send guardrail verifier; isolated hidden test suites \\
Cross-Policy Fairness & Fixed third-party reply generator distinct from all evaluated models, blinded to model identity and billing; synchronized stochastic streams via CRN seeds $\text{seed}_\ell = \text{hash}(q, \text{rep}, \ell)$ \\
\bottomrule[1.0pt]
\end{tabularx}
\end{table}

\subsection{Behavioral Priors and Progressive Task Construction}\label{sec:5.2}

\begin{figure}[htbp]
\centering
\includegraphics[width=\linewidth]{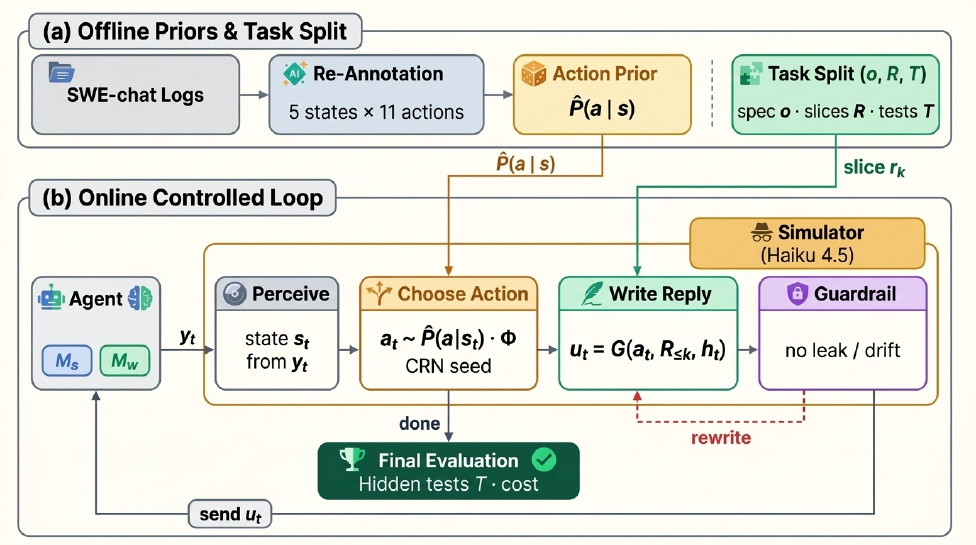}
\caption{Architecture of the controlled user simulator: (a) offline behavioral prior estimation and progressive task decomposition; (b) online four-step controlled interaction loop (turn and slice indices $t, k$ in the diagram correspond to $\ell, j$ in Section~\ref{sec:5.3}).}\label{fig:5}
\end{figure}

\paragraph{Session Denoising and Re-Annotation.}
We estimate empirical state--action transition priors from real coding sessions in SWE-chat v2~\cite{baumann2026swechat} (Figure~\ref{fig:5}a; Appendix~\ref{app:B.1}). We first strip automated system injections and template expansions to retain 15,633 user-authored sessions (158,369 user turns), cluster a 200-turn seed sample into 5 observable agent states and 11 high-level user actions (Table~\ref{tab:state_action}), and re-annotate each user turn and its preceding agent state across 2,246 turns from 245 sessions using \texttt{DeepSeek V4.1 Flash}. Manual audit showed that most turns flagged as user \emph{pushback} by the original corpus classifier~\cite{baumann2026swechat} are not genuine error corrections: after re-annotation, explicit corrections or challenges make up just $9\%$ of turns, whereas continuation actions (confirming/continuing, clarifying questions, and progress checks) total $31\%$. Dropping session-opening turns and turns without verified adjacency yields 1,982 valid state--action pairs to estimate $\hat{P}(a \mid s)$.

\begin{table}[htbp]
\centering
\caption{Distribution of observable agent states and high-level user actions in re-annotated SWE-chat.}\label{tab:state_action}
\footnotesize
\setlength{\tabcolsep}{4.2pt}
\renewcommand{\arraystretch}{1.18}
\begin{tabularx}{\linewidth}{l r >{\raggedright\arraybackslash}X r >{\raggedright\arraybackslash}X r}
\toprule[1.0pt]
\multicolumn{2}{c}{\textbf{5 Observable Agent States (Excl.\ Turn 1)}} & \multicolumn{4}{c}{\textbf{11 High-Level User Actions (Marginal Share, All Turns)}} \\
\cmidrule(lr){1-2}\cmidrule(lr){3-6}
\textbf{Agent State $s$} & \textbf{Count (\%)} & \textbf{User Action $a$} & \textbf{Share} & \textbf{User Action $a$} & \textbf{Share} \\
\midrule
Visible error & 33 (1.7\%) & New task / edit / run & 26\% & Plan / estimate / decide & 6\% \\
Completion claim & 519 (26.2\%) & Confirm / continue & 18\% & Inspect / analyze & 5\% \\
Question to user & 616 (31.1\%) & Provide context & 12\% & Provide logs / error & 3\% \\
Progress report & 146 (7.4\%) & Clarify / ask question & 11\% & Check progress & 2\% \\
Other & 668 (33.7\%) & Correct / challenge & 9\% & Summarize / document & 1\% \\
\addlinespace[2pt]
\textit{Valid transitions} & \textit{1,982 (100\%)} & Other & 6\% & \textit{Total user turns} & \textit{2,246} \\
\bottomrule[1.0pt]
\end{tabularx}
\par\vspace{3pt}{\footnotesize\tablenotestyle Note: Confirm / continue, clarify / ask question, and check progress constitute continuation actions. Marginal shares cover all 2,246 user turns, whereas $\hat{P}(a \mid s)$ is estimated from the 1,982 turns with verified adjacency to the preceding agent state.\par}
\end{table}

\paragraph{Progressive Task Decomposition.}
We represent each multi-turn task as $q = (o, R, \mathcal{T})$, with follow-up requirement slices $R = \{r_1, \dots, r_m\}$ and a physically isolated hidden test suite $\mathcal{T}$. The opening prompt $o$ preserves all output paths, function signatures, and format contracts ($79\%$ of the original specification on average), preventing artificial failures from missing interface conventions. Follow-up slices $r_j \in R$ are verbatim excerpts paired with explicit release triggers---scheduled turn progression or direct agent inquiry---and verified via sentence-level coverage audits to guarantee zero information loss or semantic drift.

\subsection{Controlled Online Interaction Loop}\label{sec:5.3}

Because swapping the user-simulator backbone alone can shift measured pass rates by up to $\sim$9\%~\cite{seshadri2026lost}, we fix the reply generator across all runs to \texttt{Claude Haiku 4.5}---distinct from every evaluated execution model---and mask routed model identities and billing metadata~\cite{panickssery2024llm}. Starting from $o$, the simulator executes a four-step loop at each user turn $\ell$ (Figure~\ref{fig:5}b; full scheduling and guardrail rules in Appendix~\ref{app:B.3}):

\begin{enumerate}
  \item \textbf{State perception.} The simulator reads only the agent's visible reply and maps it to one of the five observable states $s_\ell \in \mathcal{S} = \{\text{visible error}, \text{completion claim}, \text{question to user}, \text{progress report}, \text{other}\}$ (Table~\ref{tab:state_action}), with no access to container internals or $\mathcal{T}$.
  \item \textbf{Action selection.} A candidate action $a_\ell \sim \hat{P}(a \mid s_\ell)$ is sampled and filtered by deterministic scheduling rules $\Phi$: agent questions are answered first using matching undisclosed slices, scheduled slices release at preset turns, and out-of-scope edits are declined. Crucially, correction actions are kept only upon an explicit visible error, suppressing the $\sim$16\% of real post-completion turns that challenge the agent---without access to hidden test outcomes, ungrounded challenges could hint at latent bugs to a weak model or mislead a strong model that has already succeeded.
  \item \textbf{Constrained reply generation.} The generator produces $u_\ell = G(a_\ell, R_{\le j}, h_\ell)$ from only $a_\ell$, visible history $h_\ell$, and the $j$ slices $R_{\le j}$ disclosed so far, quoting slice text verbatim whenever stating requirements.
  \item \textbf{Pre-send guardrail check.} An independent verifier audits $u_\ell$ before transmission to block unreleased slices, test clues, or scope drift~\cite{jain2026userproxybench}; failing drafts are regenerated up to a retry cap before falling back to a deterministic safe template.
\end{enumerate}

All random draws at turn $\ell$ use deterministic CRN seeds $\text{seed}_\ell = \text{hash}(q, \text{rep}, \ell)$~\cite{law2015simulation} for task $q$ and repeat $\text{rep}$, ensuring competing policies $\pi$ face identical user behavior under identical interaction states. The session ends once all slices in $R$ are disclosed and the agent claims completion (or hits the turn cap). Hidden tests $\mathcal{T}$ then grade the terminal container state, and full-session cost $C_{\text{real}}(\xi)$---including rework turns---is billed via Section~\ref{sec:2.2}.

\subsection{Simulator Validation}\label{sec:5.4}\label{sec:6.4}

We validate the three criteria from Section~\ref{sec:5.1} across held-out SWE-chat transcripts, all live multi-turn benchmark sessions, and a controlled decomposition audit on 10 stratified \texttt{og} tasks---4 strong-only ($\Omega_{+-}$), 4 jointly solvable ($\Omega_{++}$), and 2 joint-failure ($\Omega_{--}$) tasks (Table~\ref{tab:11}).

\paragraph{Behavioral Fidelity.}
On held-out SWE-chat turns, 11-way next-action prediction reaches 34\% accuracy, well above the 26\% majority-class prior and close to the 36\% ceiling using human-annotated ground-truth states. In paired blind evaluations given identical context, human-vs.-simulator identification accuracy is $55\% \pm 7\%$, whose 95\% confidence interval spans the 50\% random baseline. Live sessions have a median length of 4 user turns, matching real SWE-chat logs; bounded by the fixed slice count and turn cap, the simulated interquartile range (3--5 turns) is tighter than in open-ended wild sessions (2--10 turns) and omits long-tail dialogues.

\paragraph{Capability Discriminability.}
Every live multi-turn session discloses 100\% of its slices in $R$ before termination. On joint-failure tasks ($\Omega_{--}$), the simulator records 0/4 passes (two repeats per task), matching the 0/6 single-turn unsplit baseline (three repeats) and confirming zero leakage-induced false passes. Across all 10 stratified audit tasks, strong and weak models pass 13/20 (65.0\%) vs.\ 8/20 (40.0\%) runs, preserving the capability gap of single-turn unsplit execution (17/30 vs.\ 12/30).

\paragraph{Cross-Policy Fairness.}
Cross-policy fairness holds by construction via a fixed third-party generator, masked model and billing metadata, and per-turn CRN synchronization (though because \texttt{Claude Haiku 4.5} shares the Claude family with the strong model in \texttt{og} and \texttt{od}, residual family-level stylistic affinity cannot be fully ruled out). Simulator LLM calls average just \$0.009 per session, adding negligible evaluation overhead.

\begin{table}[htbp]
\centering
\caption{Empirical validation metrics and results for the controlled user simulator.}\label{tab:11}
\footnotesize
\setlength{\tabcolsep}{4pt}
\renewcommand{\arraystretch}{1.22}
\begin{tabularx}{\linewidth}{>{\hsize=0.54\hsize\raggedright\arraybackslash}X>{\hsize=0.96\hsize\raggedright\arraybackslash}X>{\hsize=0.62\hsize\centering\arraybackslash}X>{\hsize=1.88\hsize\raggedright\arraybackslash}X}
\toprule[1.0pt]
\textbf{Criterion} & \textbf{Evaluation Metric} & \textbf{Result} & \textbf{Reference Baseline \& Interpretation} \\
\midrule
Behavioral Fidelity & Held-out next-action accuracy & 34\% & 11-way classification; exceeds majority-class prior (26\%) and approaches ceiling with ground-truth states (36\%) \\
 & Paired blind identification accuracy & 55\% $\pm$ 7\% & Distinguishing human vs.\ simulator replies given identical context; 95\% CI covers 50\% random baseline \\
 & User turns per session (p25 / med / p75) & 3 / 4 / 5 & Median matches SWE-chat logs (2 / 4 / 10); bounded slice count and turn cap yield tighter IQR without long-tail sessions \\
\midrule
Capability Discriminability & Sessions with incomplete slice disclosure & 0 & Every live benchmark session releases all decomposed slices in $R$ before termination \\
 & Passes on joint-failure tasks ($\Omega_{--}$) & 0 / 4 & Zero passes under simulator (2 tasks $\times$ 2 runs) and single-turn unsplit (2 tasks $\times$ 3 runs, 0 / 6); no leakage-induced false passes \\
 & Strong vs.\ weak passes on audit tasks & 13 / 20 vs.\ 8 / 20 & 10 stratified \texttt{og} tasks (2 runs each); preserves strong--weak gap of single-turn unsplit (3 runs each, 17 / 30 vs.\ 12 / 30) \\
\bottomrule[1.0pt]
\end{tabularx}
\end{table}

% Self-contained table alignment & styling macros (zero \newcolumntype conflict)
\providecommand{\rpair}[2]{\mbox{\makebox[1.85em][r]{#1}\textcolor{black!45}{\,/\,}\makebox[1.40em][r]{\textcolor{black!65}{#2}}}}
\providecommand{\rpairref}[2]{\mbox{\textcolor{black!60}{\makebox[1.85em][r]{#1}\,/\,\makebox[1.40em][r]{#2}}}}
\providecommand{\refc}[1]{\textcolor{black!60}{#1}}
\providecommand{\nodata}{\textcolor{black!35}{--}}

\section{Experimental Evaluation}\label{sec:6}

\subsection{Experimental Setup}\label{sec:6.1}

\paragraph{Benchmarks and Execution Harnesses.}
Single-agent evaluations use the open-source CLI harness \texttt{dsh}, while cross-harness multi-agent evaluations use Raven~\cite{raven2026}, which decomposes goals across sub-agents. TwinRouterBench$^*$ spans 466 tasks (Table~\ref{tab:5}): we retain 410 routine tasks from TwinRouterBench~\cite{twinrouterbench} and replace its legacy SWE subset---where current strong and weak models barely separate---with 56 containerized terminal tasks graded by hidden test suites in isolated Docker environments.

\begin{table}[htbp]
\centering
\caption{Composition and grading protocols of TwinRouterBench$^*$.}\label{tab:5}
\small
\setlength{\tabcolsep}{6pt}
\renewcommand{\arraystretch}{1.22}
\begin{tabularx}{\linewidth}{l >{\raggedright\arraybackslash}X c >{\raggedright\arraybackslash}X}
\toprule[1.0pt]
\textbf{Category} & \textbf{Sources and Composition} & \textbf{Tasks} & \textbf{Grading Protocol} \\
\midrule
Routine & Meeting summarization (QMSum~\cite{qmsum}, 145), multi-turn retrieval QA (mtRAG~\cite{mtrag}, 165), and single-turn function calling (BFCL~\cite{bfcl}, 100) from TwinRouterBench~\cite{twinrouterbench} & 410 & Blind dual-LLM grading against reference answers (tie-broken by a third judge); exact schema match for function calling. \\
\addlinespace[3pt]
Complex & Multi-step containerized terminal tasks from SETA (21), Terminal-Bench 2.0~\cite{tbench} (15), Terminal-Bench Pro (14), and OpenThoughts-TBLite~\cite{otblite} (6) & 56 & Live execution in isolated Docker containers, graded by built-in hidden test suites. \\
\bottomrule[1.0pt]
\end{tabularx}
\end{table}

\paragraph{Model Pairs and Evaluation Protocol.}
We evaluate three strong--weak pairs: \texttt{og} (Claude Opus 5.5 / GLM-5.3 Flash; 34.8\% single-turn complex-task gap), \texttt{od} (Claude Opus 5.5 / DeepSeek V4.1 Flash; 13.4\% gap), and \texttt{sl} (GPT-6.1 Sol / GPT-6 Luna; 19.0\% gap, with Sol at 60.7\%). All pairs share a single set of fine-tuned 4B router weights. Because the 56-task complex set is compact, no separate validation split is held out: Relay-Router and all baselines calibrate one operating point on single-turn \texttt{dsh}---setting $(\tau_1, \tau_2)$ under an $\epsilon = 3\%$ complex-task tolerance---and transfer it unchanged to Raven and multi-turn evaluations (exact thresholds and causal retrieval rules appear in Appendices~\ref{app:A.1}--\ref{app:A.2}). All execution models run at \texttt{low} reasoning effort. Actual inference cost follows official provider billing---including prefix-cache writes, cache reads, and handoff rewrites ($C_{\text{dec}} \approx 0$)---reported as a percentage of Strong Throughout cost within each setting. Overall pass rates are task-count weighted across all 466 tasks; complex tasks average repeated runs per task (Table~\ref{tab:7} note), while routine tasks reuse shared single-run logs.

\paragraph{Baselines.}
Beyond Strong Throughout, Weak Solo, and Cost-Matched Random (linear interpolation between Weak Solo and Strong Throughout at Relay-Router's relative cost), we compare against eight mainstream routers (ten variants): RouteLLM~\cite{routellm} (MF, BERT, CausalLLM), RouterDC~\cite{routerdc}, GraphRouter~\cite{graphrouter}, Avengers-Pro~\cite{avengerspro}, R2-Router~\cite{r2router}, vLLM Semantic Router~\cite{vllmsr}, OpenSquilla~\cite{opensquilla}, and Switchyard~\cite{switchyard} (classifier mode). RouterDC, GraphRouter, Avengers-Pro, and R2-Router are trained on our exact offline training split (disjoint from all test tasks), while the remaining methods run zero-shot with official weights or configurations. Every baseline dispatches a single model upfront from the initial prompt; its threshold is calibrated once on single-turn \texttt{dsh}---maximizing overall pass rate without exceeding Relay-Router's relative cost---and transferred unchanged. To compare routers at different realized costs, we also report matched-cost net gain over random interpolation at each method's own cost.

\subsection{Main Results}\label{sec:6.2}

Across all nine settings (three regimes $\times$ three model pairs), Relay-Router keeps overall pass rates within $-2.1\%$ to $+0.6\%$ of Strong Throughout while cutting actual inference cost to 38\%--87\% (saving 13\%--62\%; Tables~\ref{tab:7}--\ref{tab:9}, Figure~\ref{fig:1}). On the 56 complex tasks, pass rates stay within $-1.7\%$ of Strong Throughout on average ($-8.0\%$ to $+2.4\%$).

\paragraph{Single-Turn Interaction.}
On single-turn \texttt{dsh}, Relay-Router stays within $-1.7\%$ to $+0.5\%$ of Strong Throughout overall ($-4.4\%$ to $+0.9\%$ on complex tasks) at 50\%--80\% relative cost (Table~\ref{tab:7}). While Weak Solo costs just 5\%--9\%, its complex-task pass rate drops by 13.4\%--34.8\%. On \texttt{od}, upfront one-shot routers trade one subset against the other: RouteLLM variants preserve 81.0\%--84.8\% on complex tasks but slip to 82.8\%--83.4\% on routine tasks, whereas RouterDC and R2-Router reach 87.6\%--87.8\% on routine tasks but fall to 72.6\%--76.8\% on complex ones. Pairing Stage-1 offloading with Stage-2 relay lets Relay-Router reach 88.0\% on routine and 84.5\% on complex tasks simultaneously. On \texttt{og} and \texttt{sl}, where complex-task capability gaps are wider, baselines that conservatively keep complex prompts on $M_s$ (e.g., RouteLLM-BERT and CausalLLM on \texttt{og}) beat Relay-Router on complex tasks (83.6\% vs.\ 79.2\%) but still trail overall (86.2\% vs.\ 86.5\%) due to weaker routine offloading.

\begin{table}[htbp]
\centering
\caption{Single-turn routing results on \texttt{dsh}.}\label{tab:7}
\small
\setlength{\tabcolsep}{1.8pt}
\renewcommand{\arraystretch}{1.18}
\begin{tabularx}{\linewidth}{l >{\hsize=1.34\hsize\centering\arraybackslash}X >{\hsize=0.86\hsize\centering\arraybackslash}X >{\hsize=0.80\hsize\centering\arraybackslash}X >{\hsize=1.34\hsize\centering\arraybackslash}X >{\hsize=0.86\hsize\centering\arraybackslash}X >{\hsize=0.80\hsize\centering\arraybackslash}X >{\hsize=1.34\hsize\centering\arraybackslash}X >{\hsize=0.86\hsize\centering\arraybackslash}X >{\hsize=0.80\hsize\centering\arraybackslash}X}
\toprule[1.0pt]
\textbf{Method} & \multicolumn{3}{c}{\textbf{\texttt{og}} {\scriptsize\color{black!55}(Opus / GLM)}} & \multicolumn{3}{c}{\textbf{\texttt{od}} {\scriptsize\color{black!55}(Opus / DS)}} & \multicolumn{3}{c}{\textbf{\texttt{sl}} {\scriptsize\color{black!55}(Sol / Luna)}} \\
\cmidrule(lr){2-4}\cmidrule(lr){5-7}\cmidrule(lr){8-10}
 & \textbf{All/Cost} & \textbf{Comp.} & \textbf{Rout.} & \textbf{All/Cost} & \textbf{Comp.} & \textbf{Rout.} & \textbf{All/Cost} & \textbf{Comp.} & \textbf{Rout.} \\
\midrule
\refc{Strong Throughout} & \rpairref{87.1}{100} & \refc{83.6} & \refc{87.6} & \rpairref{87.1}{100} & \refc{83.6} & \refc{87.6} & \rpairref{75.5}{100} & \refc{60.7} & \refc{77.5} \\
\refc{Weak Solo} & \rpairref{79.5}{6} & \refc{48.8} & \refc{83.7} & \rpairref{78.3}{9} & \refc{70.2} & \refc{79.4} & \rpairref{67.6}{5} & \refc{41.7} & \refc{71.1} \\
\refc{Cost-Matched Random} & \rpairref{85.5}{80} & \nodata & \nodata & \rpairref{83.8}{66} & \nodata & \nodata & \rpairref{71.3}{50} & \nodata & \nodata \\
\midrule
RouteLLM-MF & \rpair{84.9}{75} & 83.0 & 85.1 & \rpair{83.0}{60} & 84.8 & 82.8 & \rpair{70.7}{49} & 60.7 & 72.1 \\
RouteLLM-BERT & \rpair{86.2}{80} & 83.6 & 86.6 & \rpair{83.2}{64} & 83.0 & 83.3 & \rpair{70.6}{40} & 61.9 & 71.8 \\
RouteLLM-CausalLLM & \rpair{86.2}{77} & 83.6 & 86.6 & \rpair{83.1}{65} & 81.0 & 83.4 & \rpair{70.7}{44} & 59.5 & 72.2 \\
RouterDC & \rpair{86.1}{75} & 73.2 & 87.9 & \rpair{85.8}{62} & 72.6 & 87.6 & \rpair{73.8}{50} & 56.5 & 76.2 \\
GraphRouter & \rpair{84.8}{67} & 72.6 & 86.4 & \rpair{84.5}{65} & 76.2 & 85.6 & \rpair{68.7}{16} & 44.0 & 72.1 \\
Avengers-Pro & \rpair{86.4}{77} & 77.4 & 87.6 & \rpair{85.6}{64} & 75.0 & 87.0 & \rpair{67.6}{5} & 41.7 & 71.1 \\
R2-Router & \rpair{86.0}{80} & 79.2 & 86.9 & \rpair{86.5}{66} & 76.8 & 87.8 & \rpair{74.0}{48} & 51.2 & 77.1 \\
vLLM Semantic Router & \rpair{85.1}{79} & 68.5 & 87.4 & \rpair{85.3}{64} & 81.5 & 85.9 & \rpair{70.6}{46} & 43.5 & 74.3 \\
OpenSquilla & \rpair{85.1}{80} & 76.2 & 86.3 & \rpair{83.8}{65} & 79.8 & 84.3 & \rpair{71.5}{49} & 48.8 & 74.6 \\
Switchyard (Classifier) & \rpair{85.0}{78} & 69.6 & 87.1 & \rpair{83.5}{65} & 74.4 & 84.8 & \rpair{73.5}{48} & 54.2 & 76.1 \\
\addlinespace[2pt]
\rowcolor{ravengold!12}\textbf{Relay-Router} & \rpair{86.5}{80} & 79.2 & 87.5 & \rpair{87.6}{66} & 84.5 & 88.0 & \rpair{73.8}{50} & 57.1 & 76.1 \\
\bottomrule[1.0pt]
\end{tabularx}
\par\vspace{3pt}{\footnotesize\tablenotestyle Note: Evaluated over 466 tasks (410 routine + 56 complex). \emph{All/Cost} reports overall pass rate (\%) / relative cost (\%, Strong Throughout = 100\%); \emph{Comp.} and \emph{Rout.} report complex and routine pass rates (\%). Complex tasks run three times per setting (a few run 1--2 times due to budget limits), averaged within each task first and then equally across tasks.\par}
\end{table}

\begin{figure}[htbp]
\centering
\includegraphics[width=0.88\linewidth]{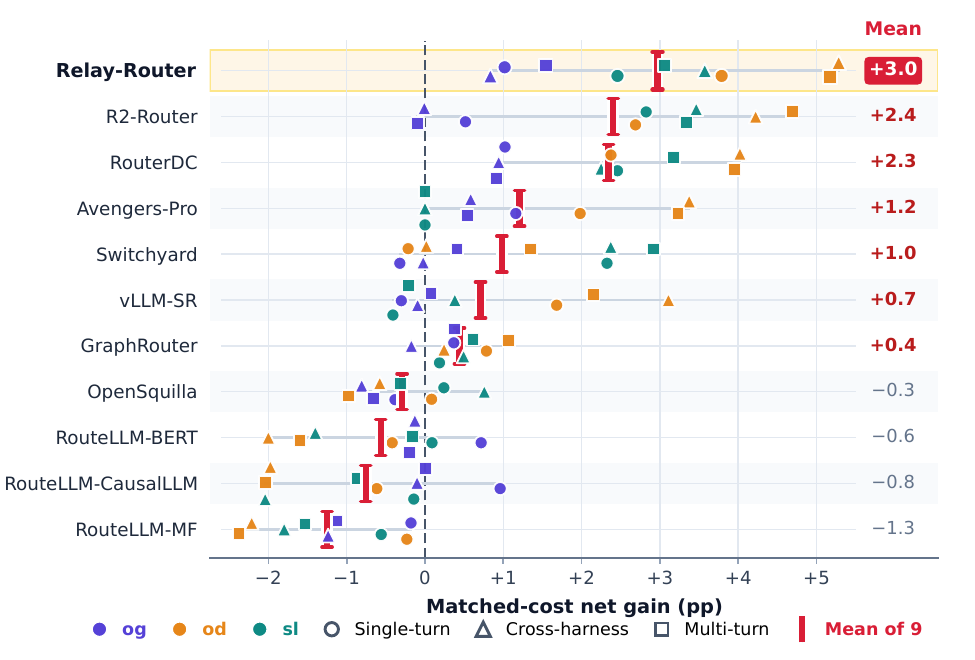}
\caption{Matched-cost net pass-rate gain of each routing method over Cost-Matched Random (pp). Each row plots a method's gains across the nine settings, with vertical bars marking the nine-setting mean.}\label{fig:netgain}
\end{figure}

\paragraph{Cross-Harness Multi-Agent Transfer.}
Transferred zero-shot to Raven~\cite{raven2026} without threshold retuning, Relay-Router achieves the highest overall pass rate among all routers on every pair ($-2.1\%$ to $+0.5\%$ vs.\ Strong Throughout) at 38\%--87\% relative cost (Table~\ref{tab:8}). In matched-cost net gain (Figure~\ref{fig:netgain}), it ranks first on \texttt{od} ($+5.3\%$) and \texttt{sl} ($+3.6\%$), and second on \texttt{og} ($+0.8\%$, just behind RouterDC's $+0.9\%$). Notably, on \texttt{od} complex tasks, Relay-Router reaches 76.2\% (vs.\ 75.3\% for Strong Throughout) at just 45\% overall relative cost.

\begin{table}[htbp]
\centering
\caption{Cross-harness multi-agent routing results on Raven.}\label{tab:8}
\small
\setlength{\tabcolsep}{1.8pt}
\renewcommand{\arraystretch}{1.18}
\begin{tabularx}{\linewidth}{l >{\hsize=1.34\hsize\centering\arraybackslash}X >{\hsize=0.86\hsize\centering\arraybackslash}X >{\hsize=0.80\hsize\centering\arraybackslash}X >{\hsize=1.34\hsize\centering\arraybackslash}X >{\hsize=0.86\hsize\centering\arraybackslash}X >{\hsize=0.80\hsize\centering\arraybackslash}X >{\hsize=1.34\hsize\centering\arraybackslash}X >{\hsize=0.86\hsize\centering\arraybackslash}X >{\hsize=0.80\hsize\centering\arraybackslash}X}
\toprule[1.0pt]
\textbf{Method} & \multicolumn{3}{c}{\textbf{\texttt{og}} {\scriptsize\color{black!55}(Opus / GLM)}} & \multicolumn{3}{c}{\textbf{\texttt{od}} {\scriptsize\color{black!55}(Opus / DS)}} & \multicolumn{3}{c}{\textbf{\texttt{sl}} {\scriptsize\color{black!55}(Sol / Luna)}} \\
\cmidrule(lr){2-4}\cmidrule(lr){5-7}\cmidrule(lr){8-10}
 & \textbf{All/Cost} & \textbf{Comp.} & \textbf{Rout.} & \textbf{All/Cost} & \textbf{Comp.} & \textbf{Rout.} & \textbf{All/Cost} & \textbf{Comp.} & \textbf{Rout.} \\
\midrule
\refc{Strong Throughout} & \rpairref{86.1}{100} & \refc{75.3} & \refc{87.6} & \rpairref{86.1}{100} & \refc{75.3} & \refc{87.6} & \rpairref{75.0}{100} & \refc{57.1} & \refc{77.5} \\
\refc{Weak Solo} & \rpairref{80.0}{5} & \refc{53.6} & \refc{83.7} & \rpairref{78.1}{8} & \refc{68.5} & \refc{79.4} & \rpairref{66.4}{6} & \refc{31.5} & \refc{71.1} \\
\refc{Cost-Matched Random} & \rpairref{85.3}{87} & \nodata & \nodata & \rpairref{81.3}{45} & \nodata & \nodata & \rpairref{69.3}{38} & \nodata & \nodata \\
\midrule
RouteLLM-MF & \rpair{83.9}{85} & 75.3 & 85.1 & \rpair{81.8}{76} & 74.7 & 82.8 & \rpair{70.0}{65} & 54.2 & 72.1 \\
RouteLLM-BERT & \rpair{85.2}{88} & 74.7 & 86.6 & \rpair{82.1}{77} & 73.5 & 83.3 & \rpair{69.3}{53} & 51.2 & 71.8 \\
RouteLLM-CausalLLM & \rpair{85.1}{86} & 74.1 & 86.6 & \rpair{82.3}{79} & 74.1 & 83.4 & \rpair{69.3}{60} & 48.2 & 72.2 \\
RouterDC & \rpair{85.5}{76} & 68.2 & 87.9 & \rpair{85.6}{48} & 71.4 & 87.6 & \rpair{72.4}{47} & 44.6 & 76.2 \\
GraphRouter & \rpair{84.0}{70} & 66.4 & 86.4 & \rpair{83.3}{65} & 66.1 & 85.6 & \rpair{67.9}{17} & 36.9 & 72.1 \\
Avengers-Pro & \rpair{85.4}{80} & 68.8 & 87.6 & \rpair{85.3}{52} & 73.2 & 87.0 & \rpair{66.4}{6} & 31.5 & 71.1 \\
R2-Router & \rpair{85.0}{83} & 70.8 & 86.9 & \rpair{85.8}{48} & 71.4 & 87.8 & \rpair{72.7}{37} & 41.1 & 77.1 \\
vLLM Semantic Router & \rpair{84.4}{75} & 62.8 & 87.4 & \rpair{84.6}{47} & 75.6 & 85.9 & \rpair{69.8}{39} & 36.9 & 74.3 \\
OpenSquilla & \rpair{84.2}{83} & 68.8 & 86.3 & \rpair{83.0}{71} & 73.8 & 84.3 & \rpair{71.0}{48} & 45.2 & 74.6 \\
Switchyard (Classifier) & \rpair{84.6}{77} & 66.7 & 87.1 & \rpair{82.9}{63} & 69.0 & 84.8 & \rpair{71.7}{38} & 39.9 & 76.1 \\
\addlinespace[2pt]
\rowcolor{ravengold!12}\textbf{Relay-Router} & \rpair{86.1}{87} & 75.9 & 87.5 & \rpair{86.6}{45} & 76.2 & 88.0 & \rpair{72.9}{38} & 49.1 & 76.1 \\
\bottomrule[1.0pt]
\end{tabularx}
\par\vspace{3pt}{\footnotesize\tablenotestyle Note: All methods reuse thresholds calibrated on single-turn \texttt{dsh}; column format and cost accounting match Table~\ref{tab:7}. Because realized relative costs vary across methods after zero-shot threshold transfer, cross-router comparisons are evaluated via matched-cost net gain in Figure~\ref{fig:netgain}.\par}
\end{table}

\paragraph{Multi-Turn Interaction.}
Under our controlled user simulator (Section~\ref{sec:5})---again without threshold retuning---Relay-Router stays within $-1.7\%$ to $+0.6\%$ of Strong Throughout overall while pushing relative costs even lower than in single-turn runs: $80\% \to 74\%$ on \texttt{og}, $66\% \to 43\%$ on \texttt{od}, and $50\% \to 41\%$ on \texttt{sl} (Table~\ref{tab:9}). Two effects drive these deeper savings. First, once a session is offloaded at $t=0$ or relayed at step 4, growing multi-turn prefixes repeatedly hit $M_w$'s cheaper cache. Second, progressive interaction narrows standalone complex-task gaps on every pair ($34.8\% \to 20.2\%$ on \texttt{og}, $13.4\% \to 0.6\%$ on \texttt{od}, and $19.0\% \to 16.1\%$ on \texttt{sl}), as Opus dips ($83.6\% \to 72.6\%$), Sol rises ($60.7\% \to 66.7\%$), and all three weak models hold steady or improve ($48.8\% \to 52.4\%$ for GLM, $70.2\% \to 72.0\%$ for DeepSeek, and $41.7\% \to 50.6\%$ for Luna).

\begin{table}[htbp]
\centering
\caption{Multi-turn routing results (\texttt{dsh} + controlled user simulator).}\label{tab:9}
\small
\setlength{\tabcolsep}{1.8pt}
\renewcommand{\arraystretch}{1.18}
\begin{tabularx}{\linewidth}{l >{\hsize=1.34\hsize\centering\arraybackslash}X >{\hsize=0.86\hsize\centering\arraybackslash}X >{\hsize=0.80\hsize\centering\arraybackslash}X >{\hsize=1.34\hsize\centering\arraybackslash}X >{\hsize=0.86\hsize\centering\arraybackslash}X >{\hsize=0.80\hsize\centering\arraybackslash}X >{\hsize=1.34\hsize\centering\arraybackslash}X >{\hsize=0.86\hsize\centering\arraybackslash}X >{\hsize=0.80\hsize\centering\arraybackslash}X}
\toprule[1.0pt]
\textbf{Method} & \multicolumn{3}{c}{\textbf{\texttt{og}} {\scriptsize\color{black!55}(Opus / GLM)}} & \multicolumn{3}{c}{\textbf{\texttt{od}} {\scriptsize\color{black!55}(Opus / DS)}} & \multicolumn{3}{c}{\textbf{\texttt{sl}} {\scriptsize\color{black!55}(Sol / Luna)}} \\
\cmidrule(lr){2-4}\cmidrule(lr){5-7}\cmidrule(lr){8-10}
 & \textbf{All/Cost} & \textbf{Comp.} & \textbf{Rout.} & \textbf{All/Cost} & \textbf{Comp.} & \textbf{Rout.} & \textbf{All/Cost} & \textbf{Comp.} & \textbf{Rout.} \\
\midrule
\refc{Strong Throughout} & \rpairref{85.8}{100} & \refc{72.6} & \refc{87.6} & \rpairref{85.8}{100} & \refc{72.6} & \refc{87.6} & \rpairref{76.2}{100} & \refc{66.7} & \refc{77.5} \\
\refc{Weak Solo} & \rpairref{79.9}{12} & \refc{52.4} & \refc{83.7} & \rpairref{78.5}{9} & \refc{72.0} & \refc{79.4} & \rpairref{68.7}{7} & \refc{50.6} & \refc{71.1} \\
\refc{Cost-Matched Random} & \rpairref{84.1}{74} & \nodata & \nodata & \rpairref{81.2}{43} & \nodata & \nodata & \rpairref{71.4}{41} & \nodata & \nodata \\
\midrule
RouteLLM-MF & \rpair{83.6}{84} & 72.6 & 85.1 & \rpair{81.5}{76} & 72.6 & 82.8 & \rpair{71.2}{57} & 64.3 & 72.1 \\
RouteLLM-BERT & \rpair{84.8}{88} & 71.4 & 86.6 & \rpair{82.2}{75} & 74.4 & 83.3 & \rpair{71.2}{40} & 66.7 & 71.8 \\
RouteLLM-CausalLLM & \rpair{84.8}{85} & 71.4 & 86.6 & \rpair{82.0}{78} & 71.4 & 83.4 & \rpair{71.3}{50} & 64.9 & 72.2 \\
RouterDC & \rpair{85.1}{76} & 64.9 & 87.9 & \rpair{85.9}{52} & 73.8 & 87.6 & \rpair{74.7}{42} & 63.7 & 76.2 \\
GraphRouter & \rpair{83.9}{66} & 65.5 & 86.4 & \rpair{83.5}{58} & 67.9 & 85.6 & \rpair{70.2}{18} & 56.0 & 72.1 \\
Avengers-Pro & \rpair{85.0}{80} & 65.5 & 87.6 & \rpair{85.5}{56} & 74.4 & 87.0 & \rpair{68.7}{7} & 50.6 & 71.1 \\
R2-Router & \rpair{84.5}{82} & 67.3 & 86.9 & \rpair{86.8}{54} & 79.2 & 87.8 & \rpair{75.1}{45} & 60.7 & 77.1 \\
vLLM Semantic Router & \rpair{84.0}{72} & 59.5 & 87.4 & \rpair{84.5}{57} & 74.4 & 85.9 & \rpair{71.8}{48} & 53.6 & 74.3 \\
OpenSquilla & \rpair{84.0}{83} & 67.3 & 86.3 & \rpair{82.5}{71} & 69.6 & 84.3 & \rpair{72.1}{53} & 54.2 & 74.6 \\
Switchyard (Classifier) & \rpair{84.4}{73} & 64.9 & 87.1 & \rpair{83.3}{52} & 72.0 & 84.8 & \rpair{74.2}{39} & 60.7 & 76.1 \\
\addlinespace[2pt]
\rowcolor{ravengold!12}\textbf{Relay-Router} & \rpair{85.6}{74} & 72.0 & 87.5 & \rpair{86.4}{43} & 75.0 & 88.0 & \rpair{74.5}{41} & 63.1 & 76.1 \\
\bottomrule[1.0pt]
\end{tabularx}
\par\vspace{3pt}{\footnotesize\tablenotestyle Note: All methods reuse thresholds calibrated on single-turn \texttt{dsh}; column format and cost accounting match Table~\ref{tab:7}.\par}
\end{table}

\paragraph{Matched-Cost Net Gain.}
In matched-cost net gain, Relay-Router ranks first in five of nine settings and within $0.3\%$ of the leader in the other four, averaging $+3.0\%$ overall (Figure~\ref{fig:netgain}) and beating the runner-up on \texttt{od} by $1.1\%$ in both single-turn and Raven runs. Conversely, the closest competitors on average---R2-Router ($+2.4\%$) and RouterDC ($+2.3\%$)---falter in specific regimes: R2-Router drops to $-0.1\%$ on multi-turn \texttt{og} ($1.6\%$ behind Relay-Router), while RouterDC trails Relay-Router by $1.2\%$--$1.4\%$ across all three \texttt{od} settings. Among the 27 configurations of RouteLLM variants (trained on generic preference data), only BERT and CausalLLM on single-turn \texttt{og} exceed $+0.1\%$ ($+0.7\%$ and $+1.0\%$); the other 25 score at most $+0.1\%$.

\subsection{Per-Pair Capability and Routing Analysis}\label{sec:6.3}

Weak models show asymmetric strengths across task types, directly shaping routed cost--quality trade-offs: under single-turn Weak Solo, GLM lags DeepSeek sharply on complex terminal tasks (48.8\% vs.\ 70.2\%) yet leads by 4.3\% on routine tasks (83.7\% vs.\ 79.4\%).

\paragraph{\texttt{og}: Wide Weak-Model Gap on Long-Horizon Tasks.}
Given GLM's 34.8\% single-turn complex-task deficit against Opus, Relay-Router keeps most long-horizon tasks on Opus, resulting in higher relative spend (74\%--87\%). Complex-task pass rates sit 4.4\% below Strong Throughout in single-turn runs and within 0.6\% in multi-turn sessions, largely because multi-turn decomposition lowers Strong Throughout by 11.0\% ($83.6\% \to 72.6\%$) versus 7.2\% for Relay-Router ($79.2\% \to 72.0\%$).

\paragraph{\texttt{od}: Strong Long-Horizon Execution, Larger Routine Gap.}
DeepSeek solves 70.2\% of complex terminal tasks solo (and 72.0\% vs.\ Opus's 72.6\% in multi-turn runs) while trailing Opus by 8.2\% on routine tasks (79.4\% vs.\ 87.6\%). Stage-1 routing accordingly keeps error-prone routine prompts on Opus (88.0\% routine pass rate), whereas Stage-2 relay offloads cost-dominant terminal trajectories to DeepSeek. Complex-task pass rates thus match or beat Strong Throughout across single-turn, Raven, and multi-turn runs (84.5\%, 76.2\%, and 75.0\%) at 43\%--66\% overall relative cost. Although \texttt{od} and \texttt{og} share Opus as $M_s$ and have comparable Weak Solo costs (8\%--9\% vs.\ 5\%--12\%), \texttt{od} cuts routed relative cost far further across all three regimes (66\%, 45\%, and 43\% vs.\ 80\%, 87\%, and 74\%), as DeepSeek safely absorbs a much larger share of complex work. As analyzed in Section~\ref{sec:3.4}, this contrasts with DeepSeek's smaller reference cost space in Section~\ref{sec:3.3}, which weights all grid points uniformly rather than reflecting competence-gated routing.

\paragraph{\texttt{sl}: Lower Complex-Task Ceilings Across Both Models.}
In \texttt{sl}, Sol reaches 57.1\%--66.7\% on complex tasks while Luna reaches 31.5\%--50.6\%. Operating at 38\%--50\% relative cost delegates substantial work to Luna; bounded by Luna's lower long-horizon ceiling---especially 31.5\% on Raven---routed complex-task pass rates sit 3.6\%--8.0\% below Strong Throughout (widest on Raven at 49.1\% vs.\ 57.1\%), translating to a 1.7\%--2.1\% gap in overall pass rate.

\section{Related Work}\label{sec:7}

Work on LLM routing and multi-model scheduling spans three main threads: upfront predictive routing, model cascades and multi-step dynamic routing, and routing evaluation benchmarks.

\subsection{Upfront Request-Level Predictive Routing}\label{sec:7.1}

Predictive routers estimate model quality or cost from the initial prompt before generation and assign a single model to serve the entire request. Early systems trained lightweight classifiers on fixed model pairs or preference logs: HybridLLM~\cite{hybridllm} predicts whether a small model matches a larger model's quality, while RouteLLM~\cite{routellm} trains matrix-factorization and classifier routers on Chatbot Arena preferences to preserve near-frontier performance on MT-Bench, MMLU, and GSM8K with fewer strong-model calls. Follow-up work has expanded both representations and routing objectives: RouterDC~\cite{routerdc} aligns query and model embeddings via dual contrastive learning; GraphRouter~\cite{graphrouter} models tasks, queries, and LLMs in a heterogeneous graph to generalize to unseen models; Avengers-Pro~\cite{avengerspro} clusters query embeddings along accuracy--efficiency frontiers; R2-Router~\cite{r2router} jointly selects models and output token budgets; and UniRoute~\cite{uniroute} onboards new models zero-shot via probe features. In parallel, low-latency discriminative gateways such as vLLM Semantic Router~\cite{vllmsr} and Jev~\cite{jev} classify upfront whether a prompt warrants extended reasoning or a frontier model.

Because all of these methods commit to a single model before execution begins, they rely entirely on difficulty signals visible in the initial prompt. While self-contained requests such as summarization or retrieval QA expose such signals upfront, bottlenecks in long-horizon workflows---such as dependency conflicts, repository conventions, or hidden test constraints in terminal tasks---often surface only through environment interaction. Relay-Router instead conditions on paired model cards and retrieved pair-specific outcomes, and complements upfront offloading with a Stage-2 relay check after the strong model's first three working steps.

\subsection{Model Cascades and Multi-Step Dynamic Routing}\label{sec:7.2}

A second line of work moves beyond prompt-only dispatch through verification cascades or multi-step switching. In stateless QA, FrugalGPT~\cite{frugalgpt} queries models from weak to strong until a confidence score clears a threshold, while AutoMix~\cite{automix} and Cascade Routing~\cite{cascade} refine escalation via self-verification, POMDP policies, and optimality bounds. Weak-first cascades work well in standalone generation because an escalated strong model can cheaply discard prior drafts and regenerate from scratch. In stateful tool-use workflows, however, flawed early reasoning and tool actions from a weak model pollute dialogue history and mutate the environment, imposing extra context and recovery costs whether the strong model resumes mid-course or restarts. Agent escalation systems such as SWE-Router~\cite{swerouter} and Switchyard~\cite{switchyard} trigger upgrades from early trajectory signals, LLM-judge checks, or tool errors, yet still expose initial exploration and environment state to the weak model.

Other approaches switch models across steps or sub-agents within a trajectory. Router-R1~\cite{routerr1} uses reinforcement learning to interleave models across reasoning rounds; MasRouter~\cite{masrouter} jointly selects collaboration topology, roles, and backbones in multi-agent systems; and Whose Turn~\cite{whoseturn} routes zero-shot at user-turn boundaries, observing that switching back up to a strong model rarely recoups its cache-rewrite cost. Although trained step-level routers can reduce spend on targeted workloads (e.g., saving $\sim$53\% over unrouted Opus in TwinRouterBench~\cite{twinrouterbench}), differentiated prefix-cache pricing penalizes mid-trajectory switching: changing models breaks prefix-cache continuity, and repeated switches trigger full-prefix rewrite charges that erode unit-price savings. Recent systems therefore enforce cache-aware switching constraints---locking models within tool loops~\cite{vllmsr,augment}, switching only at natural context boundaries~\cite{copilot,hiroute}, or penalizing switches by prefix length~\cite{cloudflare}. Complementing these findings, AgentBaton~\cite{agentbaton} shows that strong-to-weak handoffs outperform weak-first escalation on long-horizon tasks, and Handoff Curves~\cite{handoffcurves} characterizes how handoff timing shapes cost--quality trade-offs.

Relay-Router builds on strong-then-weak handoffs and cache-aware switching with three distinctions. First, combining upfront offloading with at most one early relay (after three strong working steps, while the prefix is still short) captures initial runtime feedback while strictly bounding cache-rewrite cost. Second, our offline pipeline selects partner models by actual inference cost under itemized prefix-cache billing and usage inflation. Third, conditioning our 4B discriminative router on paired model cards and pair-specific outcomes enables weight sharing across model pairs and parameter-free adaptation to recurring tasks via an external experience store.

\subsection{Routing Benchmarks and Evaluation Protocols}\label{sec:7.3}

Routing benchmarks have evolved from offline QA log replay to live agent execution. Offline suites such as RouterBench~\cite{routerbench} and LLMRouterBench~\cite{llmrouterbench} replay pre-recorded outputs priced at nominal list rates; even when incorporating agentic datasets such as SWE-Bench or $\tau^2$-Bench, they evaluate static per-query selection without mid-task switching or prefix-cache billing. More recent agent benchmarks---TwinRouterBench~\cite{twinrouterbench}, PinchBench~\cite{pinchbench}, and Claw-SWE-Bench~\cite{clawswe}---run tasks inside live containers or harnesses with native prefix-cache accounting. Meanwhile, independent audits of open-source and commercial routers~\cite{iu2026,dlr2026} find that at matched cost or call share, many routers fail to beat random or fixed-share assignment between curated models---motivating our explicit reporting of Strong Throughout, Weak Solo, and Cost-Matched Random baselines.

Current live agent routing benchmarks nevertheless remain restricted to single-turn execution or fixed turn splits, lacking an interactive user whose follow-ups and error feedback adapt to intermediate agent behavior. We retain isolated container execution, native prefix-cache billing, and matched-cost baselines while introducing a controlled user simulator grounded in real coding-session statistics, enabling fair closed-loop evaluation across single-turn, multi-turn, and cross-harness multi-agent settings.

\section{Conclusion}\label{sec:8}

We presented Relay-Router, a model routing framework built around the prefix-cache economics, weak-model usage inflation, delayed task bottlenecks, and multi-turn dynamics of real-world agentic workflows. Offline, Relay-Router jointly models itemized prefix-cache billing and weak-model usage inflation, decoupling cost-space screening from quadrant-based pass-rate validation to select partner models by actual inference cost. Online, a fine-tuned 4B discriminative router conditions on paired model cards and retrieved pair-specific outcomes to combine upfront offloading with an optional single relay after the strong model's first three working steps---bounding cache-rewrite overhead while adapting to recurring tasks without retraining. Paired with a controlled user simulator grounded in large-scale real coding-session statistics, evaluations across the 466 routine and containerized terminal tasks of TwinRouterBench$^*$---spanning three strong--weak model pairs and nine single-turn, multi-turn, and cross-harness multi-agent settings---show that Relay-Router matches Strong Throughout pass rates ($-2.1\%$ to $+0.6\%$, $-0.5\%$ on average) while cutting actual inference cost by about 42\% on average (13\%--62\%). At matched cost, it outperforms random routing by 3.0\% on average, surpassing all eight mainstream baselines.

Two directions remain for future work:
\begin{itemize}
  \item \textbf{Adaptive handoff timing and signal-driven rerouting.} Relay-Router currently fixes its Stage-2 check at $k = 3$ working steps and enforces a strict one-way handoff. Future work can explore adaptive check timing driven by early uncertainty signals, as well as controlled mid-course recovery---switching back to the strong model upon explicit test failures or user corrections when expected quality recovery justifies the cache-rewrite cost.
  \item \textbf{Larger-scale benchmarks and online closed-loop evolution.} Given our compact 56-task complex terminal set, routing thresholds were calibrated once on single-turn \texttt{dsh} before zero-shot transfer to multi-turn and multi-agent settings, and experience reuse was evaluated over causal task streams. Scaling interactive terminal benchmarks and validating continual online experience write-back and staleness management in live production traffic are natural next steps.
\end{itemize}

\begingroup
\raggedright

\endgroup

\clearpage
\appendix
% Show the appendix name before the letter in headings, the contents and PDF bookmarks,
% while \ref still yields the bare letter (the text already writes "Appendix~\ref{...}").
\makeatletter
\renewcommand\thesection{\appprefix\Alph{section}}
\renewcommand\thesubsection{\Alph{section}.\arabic{subsection}}
\let\rr@seccntformat\@seccntformat
\renewcommand\@seccntformat[1]{{\protected\def\appprefix{\appendixname~}\rr@seccntformat{#1}}}
\makeatother
\pdfstringdefDisableCommands{\def\appprefix{\appendixname\space}}
\addtocontents{toc}{\protect\rrapptoc}
\section{Actual Inference Cost Modeling and Validation Details}\label{app:C}

\subsection{Fixed-Trajectory Break-Even Case Analysis}\label{app:C.1}

The closed-form analysis in Section~\ref{sec:3.1} follows Section~\ref{sec:2.2}'s itemized pricing model under ideal prefix reuse: each model cold-starts on its first call and reuses its full prior cached prefix on revisits, with no TTL expiry, random eviction, or lookback overflow. With zero weak calls ($X_w = K_w = 0$ and $K_s = L_T$), $G_w = 0$ identically. Under append-only history ($L_T \ge K_s$) and $h_s \ge 0$, the tail write saving satisfies $E_{\text{tail}} = h_s(L_T - K_s) \ge 0$. For the strong-then-weak single relay of Section~\ref{sec:4}, $h_s > 0$ and $K_s < L_T$ ensure $E_{\text{tail}} > 0$, which can yield $G_w > 0$ even when $\alpha \le 0$ if $E_{\text{tail}}$ is large enough.

When execution returns to $M_s$ on the final step ($K_s = L_T$, so $E_{\text{tail}} = 0$)---or when evaluating the conservative tail-free lower bound $G_w^{\text{base}} = K_w(N_{\text{eff}}\alpha - h_w) \le G_w$---break-even is independent of $E_{\text{tail}}$. For $h_w \ge 0$ and $X_w \ge K_w$, rearranging the cache-read and cache-write terms gives:

\[
(p_s^{\text{read}} - p_w^{\text{read}})X_w - h_w K_w
= (p_s^{\text{read}} - p_w^{\text{read}})(X_w - K_w) + (p_s^{\text{read}} - p_w^{\text{write}})K_w .
\]

An immediate sufficient condition follows: if $p_w^{\text{write}} \le p_s^{\text{read}}$ (hence $p_w^{\text{read}} \le p_s^{\text{read}}$) and $p_w^{\text{out}} \le p_s^{\text{out}}$, then $G_w^{\text{base}} \ge 0$ (and $G_w \ge 0$ whenever $h_s \ge 0$) at every weak-call share. Because writing $M_w$'s cache costs no more per token than reading $M_s$'s, no switching pattern can exceed Strong Throughout cost. Otherwise, break-even at $E_{\text{tail}} = 0$ splits on $h_w$:
\begin{itemize}
  \item \textbf{Write surcharge ($h_w > 0$).} $G_w^{\text{base}} \ge 0$ holds iff $\alpha > 0$ and $N_{\text{eff}} \ge h_w / \alpha$, requiring both a positive effective price spread and enough cache reuse to amortize the initial write.
  \item \textbf{Write--read parity ($h_w = 0$).} No write amortization is needed and $G_w^{\text{base}} \ge 0 \iff \alpha \ge 0$ (with $G_w^{\text{base}} = 0$ at $\alpha = 0$), though the output-to-input threshold still applies.
\end{itemize}

Under read-price inversion ($p_w^{\text{read}} > p_s^{\text{read}}$) with $E_{\text{tail}} = 0$, longer inputs compound read-tier losses: if $p_w^{\text{out}} \ge p_s^{\text{out}}$, then $\alpha < 0$ identically and no amount of cache reuse yields savings on $G_w^{\text{base}}$. Net savings require $p_w^{\text{out}} < p_s^{\text{out}}$ and an output-to-input ratio $\theta$ above

\[
\theta_0 = \frac{p_w^{\text{read}} - p_s^{\text{read}}}{p_s^{\text{out}} - p_w^{\text{out}}} ,
\]

specifically $\theta > \theta_0$ with $N_{\text{eff}} \ge h_w / \alpha$ when $h_w > 0$, or $\theta \ge \theta_0$ when $h_w = 0$ (equality gives $\alpha = 0$ and $G_w^{\text{base}} = 0$). Whenever $E_{\text{tail}} > 0$, break-even reverts to the general criterion $K_w(N_{\text{eff}}\alpha - h_w) + E_{\text{tail}} \ge 0$.

\subsection{Single-Model Calibration and Mixed-Trajectory Recurrences}\label{app:C.2}

\paragraph{Single-Model Parameter Aggregation.}
At the Weak Solo and Strong Throughout endpoints under matched task weights, let $\bar{C}_m = \mathbb{E}_x[C_m(\xi_m(x))]$ be mean per-task cost, $N_m = \mathbb{E}_x[T_m(x)]$ mean step count, and $c_m^{\text{call}} = \bar{C}_m / N_m$ mean cost per call, giving the exact endpoint identity $\rho_{\text{eff}}(w, s) = \lambda_N \cdot (c_w^{\text{call}} / c_s^{\text{call}})$. For each standalone run, we log total calls $n$, total billed output tokens $o$, summed positive context increments $d$ across contiguous steps, and valid increment steps $a$. Hierarchical aggregation over a shared task set---averaging across repeats per task, across tasks per dataset, and equally across datasets---yields $\bar n_m, \bar o_m, \bar d_m, \bar a_m$. Setting

\[
N_m = \bar n_m, \qquad O_m = \frac{\bar o_m}{\bar n_m}, \qquad \Delta_m = \frac{\bar d_m}{\bar a_m}
\]

recovers the four dimensionless inflation factors $\lambda_N = N_w / N_s$, $\lambda_O = O_w / O_s$, $\lambda_\Delta = \Delta_w / \Delta_s$, $g_s = \Delta_s / O_s$ and the token scale $O_s$ in Table~\ref{tab:factors}.

\paragraph{Progress Interpolation, Discretization, and Recurrence Equations.}
Given initial prompt length $L_0 = L_{\text{in}}(1)$ (distinct from the pre-call initialization $L_{\text{in}}(0) = 0$ in Section~\ref{sec:2.2}), reference strong call count $N_0$, and continuous target weak-call share $q$, we interpolate total mixed calls under constant per-step progress and discretize integer counts $(n_s, n_w)$:

\[
\widehat N = \max\!\left(1,\; \operatorname{round}\frac{N_0}{(1 - q) + q / \lambda_N}\right),
\qquad n_w = \operatorname{round}(q\widehat N),
\qquad n_s = \widehat N - n_w ,
\]

with realized weak share $q_{\text{real}} = n_w / \widehat N$ (cost-space integrals retain continuous $q$ on the horizontal axis while billing the discretized $(n_s, n_w)$ schedule). Here each strong step contributes $1/N_0$ of task progress and each weak step $1/(\lambda_N N_0)$, matching $N_0$ at $q = 0$ and $\approx \lambda_N N_0$ at $q = 1$; note that $q$ is a call-count share rather than a progress share, serving as an interpolation assumption linking the two standalone endpoints. Given step assignments $m_t \in \{M_s, M_w\}$, input length $L_t$ and billed output $Y_t$ ($L_{\text{in}}(t)$ and $N_{\text{out}}(t)$ in Section~\ref{sec:2.2}) evolve as:

\[
L_1 = L_0, \qquad
L_{t+1} = L_t + \Delta_s
\begin{cases}
1, & m_t = M_s, \\
\lambda_\Delta, & m_t = M_w,
\end{cases}
\qquad
Y_t = O_s
\begin{cases}
1, & m_t = M_s, \\
\lambda_O, & m_t = M_w.
\end{cases}
\]

Per-request billing uses Section~\ref{sec:2.2}'s independent prefix-reuse model, omitting wall-clock TTL expiry and random eviction offline while enforcing provider cache-lookback limits and treating newly generated outputs as uncached. Under approximate uniform interleaving ($n_s > 0$), the $n_w$ weak calls are split evenly across $n_s$ segments, each ending with a strong call ($n_s = 0$ reduces to Weak Solo; $n_w = 0$ to Strong Throughout). When $M_s$'s provider enforces a lookback limit (e.g., 20 blocks), conservatively assuming $b = 2$ new blocks per step bounds the gap $r$ between consecutive strong calls to $2r < 20$, so $r \le 9$ (at most 8 consecutive weak calls) and the asymptotic weak share is capped at $q_{\max} = 8/9$ (finite trajectories are checked individually, exempting the initial cold-start strong call). Without lookback limits---or under single relay, which never revisits $M_s$---$q_{\max} = 1$.

\subsection{Schedule-Shift Analysis and Validation Protocol Details}\label{app:C.3}

\paragraph{Scope of Cost-Space Metrics.}
We fix $L_0 = 8{,}000$ and a unified context ceiling $H = 10^6$ (deployments must also respect model-specific context and output caps). When $A > 0$, $V / A$ measures the conditional mean saving depth inside the saving region (undefined at $A = 0$). Infeasible grid points outside $\mathcal{F}$ contribute zero benefit (truncated runs are never treated as zero-cost completions), and both the feasible domain share and cost overrun $\max(0, \kappa - 1)$ are tracked alongside $(A, V)$. Because $(A, V)$ integrate uniformly over integer $N_0$ and $q$ (log-horizon weighting is an optional sensitivity check omitted here), comparing weak candidates requires fixing $M_s$, the workload, $L_0$, shared calibration tasks, call schedule, and scan domain; comparing schedules requires fixing the shared domain; and $V$ cannot rank absolute spend across different strong models.

\paragraph{52-Task Calibration Comparison and Shift Decomposition.}
Section~\ref{sec:3.3}'s schedule comparison uses a 52-task tool-use calibration set across four datasets with Claude Opus 5.5 as $M_s$ ($O_s \approx 494$, $\Delta_s \approx 1{,}105$, $g_s \approx 2.24$) under that batch's effective price schedule; both schedules reuse the same standalone parameters without schedule-specific refitting. Numerical integration over the shared domain $\mathcal{G} = \{1,\dots,898\} \times [0, 8/9]$ evaluates every integer $N_0$ across 320 equidistant $q$-midpoints (capping single relay at $q \le 8/9$ to isolate pure schedule effects; Table~\ref{tab:candidates}).

\begin{table}[htbp]
\centering
\caption{Cost-space comparison across the three candidate weak models.}\label{tab:candidates}
\footnotesize
\setlength{\tabcolsep}{4.5pt}
\renewcommand{\arraystretch}{1.18}
\begin{tabularx}{\linewidth}{>{\raggedright\arraybackslash}Xrrrrrrrr}
\toprule[1.0pt]
 & \multicolumn{4}{c}{\textbf{Single-Model Params \& Quality}} & \multicolumn{2}{c}{\textbf{Uniform Interleaving}} & \multicolumn{2}{c}{\textbf{Single Relay}} \\
\cmidrule(lr){2-5}\cmidrule(lr){6-7}\cmidrule(lr){8-9}
\textbf{Candidate Weak Model} & $\lambda_N$ & $\lambda_O$ & $\lambda_\Delta$ & \textbf{Mean Quality} & $A$ & $V$ & $A$ & $V$ \\
\midrule
GLM-5.3 Flash & 2.154 & 0.814 & 0.689 & 48.9\% & 85.29\% & 10.23\% & 86.78\% & 25.36\% \\
DeepSeek V4.1 Flash & 3.107 & 1.885 & 1.603 & 67.4\% & 0.096\% & 0.0189\% & 56.48\% & 10.33\% \\
GPT-6 Luna & 1.935 & 0.429 & 0.650 & 37.7\% & 91.19\% & 19.74\% & 91.68\% & 35.46\% \\
\bottomrule[1.0pt]
\end{tabularx}
\par\vspace{3pt}{\footnotesize\tablenotestyle Note: Strong model is Claude Opus 5.5 with $L_0 = 8{,}000$ over the shared scan domain $N_0 \in \{1,\dots,898\},\; q \in [0, 8/9]$. Aggregated identically (per-task mean followed by equal-weight mean across datasets, rather than an unweighted 52-task average or routed pass rate), standalone Opus quality is 79.3\%. Both $A$ and $V$ integrate over the shared domain with infeasible points set to zero; near-zero regions (e.g., DeepSeek under uniform interleaving) are grid-sensitive and effectively vanish. For GLM, DeepSeek, and Luna respectively, feasible domain shares (uniform / relay) are 87.65\% / 87.63\%, 57.63\% / 57.67\%, and 92.45\% / 92.43\%; domain-averaged cost overrun is 15.66\% for DeepSeek under uniform interleaving and $\le 0.01\%$ otherwise.\par}
\end{table}

At any jointly feasible grid point $(N_0, q)$, both schedules execute the same call counts $(n_s, n_w)$ and total billed outputs, differing only in cumulative inputs $X_m^{(a)}$ and final cached prefixes $K_m^{(a)}$ ($a \in \{\text{uniform}, \text{relay}\}$). Under ideal prefix reuse, output charges cancel out, leaving the exact cost shift:

\[
C_R^{(\text{relay})} - C_R^{(\text{uniform})}
= \sum_{m \in \{s, w\}} \left[
 p_m^{\text{read}}\bigl(X_m^{(\text{relay})} - X_m^{(\text{uniform})}\bigr)
 + h_m\bigl(K_m^{(\text{relay})} - K_m^{(\text{uniform})}\bigr)
\right] .
\]

Unlike $E_{\text{tail}}$ in Section~\ref{sec:3.1}, which isolates early strong exit on a fixed trajectory, changing schedules alters the entire input-length progression and cannot be reduced to $E_{\text{tail}}$ alone. Its sign depends on price tiers and context-increment ratios rather than being universally negative, and the shift in Figure~\ref{fig:costspace} reflects reordered input reads and cache writes rather than simulated repeated cache expiry.

\paragraph{One-Dimensional Cost-Pressure Curve for 3-Step Single Relay.}
For Route~2 in Section~\ref{sec:2.2} (where $M_s$ runs the first 3 working steps before handing off to $M_w$), fixing $k = 3$ removes $q$ as a free parameter. Under constant-progress scaling, each Strong Throughout horizon $N_0 \ge 1$ determines:

\[
n_s = \min(N_0, 3), \qquad
n_w = \operatorname{round}\!\left[\lambda_N \max(N_0 - 3, 0)\right], \qquad
q_{\text{real}} = \frac{n_w}{n_s + n_w} .
\]

\begin{figure}[htbp]
\centering
\includegraphics[width=\linewidth]{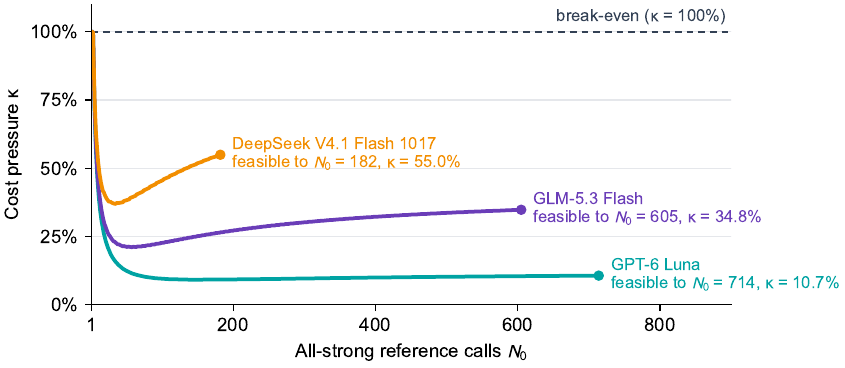}
\caption{Predicted cost pressure $\kappa$ when the strong model executes the first 3 working steps (Route~2).}\label{fig:costspace_fixed3}
\end{figure}

Evaluating strong-then-weak billing along the resulting 1D locus $(N_0, q_{\text{real}})$ yields Figure~\ref{fig:costspace_fixed3} (exempt from the $8/9$ revisit cap, bounded by $H = 10^6$, with $\kappa = 1$ for $N_0 \le 3$). This 1D curve characterizes the fixed $k = 3$ route directly and should not be conflated with the 2D plane integrals in Table~\ref{tab:candidates}.

\paragraph{Protocol and Dollar Breakdown for \texttt{od} Leave-One-Out Validation.}
Separate from the 52 calibration tasks above, this validation uses the 56 \texttt{od} complex test tasks from Section~\ref{sec:6.1}. Dropping 5 tasks with abnormal termination or incomplete usage logs in at least one route leaves 51 complete tasks (normally terminated runs that fail test grading are kept, leaving Section~\ref{sec:6}'s denominator and pass rates unchanged; only working-step calls are modeled, excluding auxiliary calls). Every prediction in Tables~\ref{tab:od_validation} and~\ref{tab:od_validation_full} calibrates inflation factors strictly on the 50-task leave-one-out fold. This tests conditional extrapolation given the single-model endpoint $(N_0, L_0)$ rather than prompt-only horizon prediction: the first three rows use zero mixed-trajectory data from the held-out task, while the final diagnostic row plugs in realized strong/weak call counts to separate step-interpolation error from pricing and context-recurrence error.

\begin{table}[htbp]
\centering
\caption{Leave-one-out validation on 51 \texttt{od} complex tasks: dollar and call-count breakdown.}\label{tab:od_validation_full}
\small
\renewcommand{\arraystretch}{1.18}
\begin{tabularx}{\linewidth}{Xrrr}
\toprule[1.0pt]
\textbf{Evaluated Quantity (51-Task Aggregate)} & \textbf{Predicted} & \textbf{Measured} & \textbf{Rel.\ Bias} \\
\midrule
Strong Throughout reference cost & \$6.530 & \$6.562 & $-0.5\%$ \\
Single relay: total call count & 430 & 341 & $+26.1\%$ \\
Single relay: full \emph{ex ante} extrapolated cost & \$5.267 & \$4.992 & $+5.5\%$ \\
Single relay: conditional cost given realized calls (diagnostic) & \$5.172 & \$4.992 & $+3.6\%$ \\
\bottomrule[1.0pt]
\end{tabularx}
\par\vspace{3pt}{\footnotesize\tablenotestyle Note: Leave-one-task-out conditional validation across 51 complete \texttt{od} complex tasks, with measured spend repriced under a unified price schedule.\par}
\end{table}

\subsection{Offline Calibration Protocols and Accounting Boundaries}\label{app:C.4}

\paragraph{Comparable Telemetry and Shared-Task Calibration.}
Offline calibration logs disjoint four-tier token counts, contiguous context-segment markers, error flags, and task outcomes per request under matched model builds, providers, reasoning efforts, and harnesses; anomalous run costs are tracked separately and missing telemetry is never imputed as zero. Step increments are computed strictly within contiguous append-only segments (excluding cross-compaction or reset jumps); single-step tasks are omitted from increment estimation rather than defaulting missing ratios to $1$; and infrastructure-truncated runs are filtered out while normally completed failed runs are retained (with pass rates tallied separately). All candidates are calibrated on a common task set, falling back to Section~\ref{sec:3.1}'s fixed-trajectory criteria when multi-step increment logs are unavailable.

\paragraph{Dual Validation Regimes and Ranking Stability.}
Candidate screening holds $M_s$ and measured $L_0$ fixed to compare $A$, $V$, cost overrun, and standalone quality over a shared domain and target schedule, retaining multiple candidates for empirical validation whenever rankings flip across reasonable schedules or weightings. Independent mixed-trajectory validation separates two checks without conflation: (i) plugging in realized call counts to test pricing and context-recurrence accuracy, and (ii) using only standalone endpoint factors to test end-to-end extrapolation including step interpolation, while tracking gaps between actual provider billing and ideal prefix caching separately.

\paragraph{Error Sources and Modeling Scope.}
Cost pressure $\kappa$ and saving volume $V$ are offline screening metrics for diagnosing inflation risk and pruning candidate pools rather than point forecasts for individual unseen rollouts. First, because cumulative input tokens grow quadratically with step count ($\sum_{t=1}^{N} L_t = N L_0 + \frac{N(N-1)}{2}\Delta$ for constant $\Delta$, or $N L_0 + \sum_{j=1}^{N-1}(N-j)\Delta_j$ for variable increments), evaluating the model at mean inflation factors yields a representative-trajectory cost that, by Jensen's inequality, generally differs from $\mathbb{E}[C(\xi)]$; validation therefore compares aggregate portfolio spend directly rather than inferring mean accuracy from endpoint alignment. Second, post-handoff trajectory shifts, altered output lengths, position-dependent tool outputs, and live cache TTL or eviction dynamics introduce residual variance. Finally, the cost model does not predict task pass rates, set the relay step $k$ or thresholds $(\tau_1, \tau_2)$, or replace the pairwise competence priors (model cards, experience store, and handoff outcomes) used by the online router in Section~\ref{sec:4}.

\paragraph{Quadrant Expansion and Bidirectional Selection Rules.}
Section~\ref{sec:3.4}'s four-quadrant decomposition captures realized route probabilities across all four outcome regions---including uncaptured savings in $\Omega_{++}$, misrouted non-relayable tasks, and cost shifts in $\Omega_{-+}$ and $\Omega_{--}$---using quadrant-conditional expectations rather than global averages. Keeping only the Weak Solo term on $\Omega_{++}$ and the relay term on $\Omega_{+-}^{\text{relay}}$ yields the two-term approximation $P(\Omega_{++})\,\mathbb{E}[C_s - C_w \mid \Omega_{++}] + P(\Omega_{+-}^{\text{relay}})\,\mathbb{E}[C_s - C_{\text{relay}} \mid \Omega_{+-}^{\text{relay}}]$, which omits $\Omega_{-+}$ and $\Omega_{--}$ and is thus neither a universal upper bound nor an unbiased net-benefit estimator.

In partner selection, pass-rate differences are not converted into arbitrary dollar penalties or uncalibrated soft weights; instead, deployment targets set the quality tolerance $\epsilon$ directly ($\epsilon = 3\%$ in Section~\ref{sec:6.1}). For cost reduction (given a strong primary model), we enforce $\overline{\text{Pass}}(\pi) \ge \overline{\text{Pass}}(M_s) - \epsilon$, prune candidates with non-positive net savings $\mathbb{E}_x[C_s(x) - C_\pi(x) - C_{\text{dec}}(x)] \le 0$, and pick the feasible weak partner maximizing net savings. Symmetrically, for quality assurance (given a weak primary model), we filter for strong partners clearing a target pass-rate floor and minimize incremental cost $\Delta C$ (any candidate achieving higher pass rate at $\Delta C \le 0$ dominates immediately), using marginal efficiency $\Delta\text{Pass} / \Delta C$ only as a tie-breaker among feasible candidates with $\Delta C > 0$.

\clearpage
\section{Routing Decision Model Details}\label{app:A}

\subsection{Input Format and Retrieval Pools}\label{app:A.1}

\begin{itemize}
  \item \textbf{Conversation view.} The router receives the dialogue stripped of system prompts, with tool calls serialized as \texttt{[tool-call name arguments]}. Stage-1 checks take only the initial user request; Stage-2 checks append the assistant replies, tool calls, and environment outputs from the strong model's first three working steps.
  \item \textbf{Paired model cards.} Each card lists the model's public role, itemized token rates, relative price ratios, and general lightweight-model traits (excluding benchmark leaderboard scores), populated with the active pair's model names. Switching across \texttt{og}, \texttt{od}, and \texttt{sl} swaps only the paired model cards and experience store while keeping the 4B router weights fixed.
  \item \textbf{Pair-specific historical outcomes.} Incoming requests are embedded with \texttt{Qwen3-Embedding-0.6B}~\cite{qwenemb} using an instruction prefix tuned for matching task type and complexity, retrieving the top-20 cosine-similar entries from the active pair's store. At Stage~1, the retrieval pool combines an offline seed pool (384 development routine tasks and 60 held-out terminal tasks) with earlier completed tasks in a causal evaluation stream (labeled from their Strong Throughout and Weak Solo runs). Each entry pairs a request excerpt and cosine similarity score with a one-line outcome summary (e.g., ``requires strong model: weak pass rate 0\%, strong 100\%''); retrieval filters out only the query itself and exact text duplicates, allowing distinct tasks from the same source benchmark. At Stage~2, handoff priors provide three-route outcomes (Weak Solo, Single Relay, and Strong Throughout) from a separate development batch of long-horizon terminal tasks disjoint from the test set.
\end{itemize}

\subsection{Fine-Tuning and Threshold Calibration}\label{app:A.2}

\begin{itemize}
  \item \textbf{Base model and fine-tuning.} We fine-tune \texttt{StartLux-Decision-v1-4B} via LoRA ($\text{rank} = 16$) and merge the adapters into full weights for inference. Because \texttt{StartLux-Decision-v1-4B} carries a CC BY-NC license, commercial deployment requires separate licensing or a commercially permissive discriminative backbone.
  \item \textbf{Training data and mixed-input supervision.} We build 444 training instances per pair across \texttt{og}, \texttt{od}, and \texttt{sl} (384 development routine tasks and 60 held-out terminal tasks, each supervised with that pair's multi-run empirical pass rate as a soft target), strictly excluding all complex test tasks. Retrieved top-20 records are retained in 50\% of training instances and dropped in the other 50\%.
  \item \textbf{Cross-stage weight reuse.} Router weights are fine-tuned solely on Stage-1 queries ($q_1$) and reused directly for Stage-2 relay checks ($q_2$) conditioned on the three-step trajectory and three-route handoff outcomes, with no further training.
  \item \textbf{Threshold calibration and route plans.} On single-turn \texttt{dsh}, we estimate complex-task pass rates from pooled per-task route averages and choose the lowest-cost thresholds $(\tau_1, \tau_2)$ within $\epsilon = 3\%$ of Strong Throughout: $(0.9700, 0.9225)$ for \texttt{og}, $(0.9848, 0.8909)$ for \texttt{od}, and $(0.9564, 0.9038)$ for \texttt{sl}. Owing to pooling optimism and run-to-run variance, realized single-turn complex-task deltas are $-4.4\%$, $+0.9\%$, and $-3.6\%$; these thresholds transfer unchanged to Raven and multi-turn evaluations. For reproducible multi-run comparisons, routing decisions are precomputed into deterministic route plans shared across repeats, with Stage-2 checks reading the first three working steps of the corresponding Strong Throughout run.
\end{itemize}

\subsection{Online Runtime and Local Deployment}\label{app:A.3}

\paragraph{Run-Level Decision Caching.}
Callers tag all requests within a task execution with a shared run ID. The proxy runs Stage~1 at run start and, if needed, Stage~2 after the third cumulative working step, caching the chosen route by run ID. Sharing a route across sub-agents does not merge their contexts into a single append-only chain: prefix-cache reads and writes are billed independently per contiguous context chain, Section~\ref{sec:3}'s single-trajectory equations apply to each chain, and multi-agent task cost sums spend across chains. The proxy logs the chosen route, predicted probability, and actual cost per request.

\paragraph{Working-Step Counting.}
Every non-auxiliary call from the main agent or any sub-agent counts as one working step, while lightweight auxiliary calls are excluded (Section~\ref{sec:2.3}). In multi-agent harnesses such as Raven~\cite{raven2026}, counting only host-agent calls could let the ``first three steps'' span an entire task; counting working calls across all agents anchors the three-step window to early execution in both single- and multi-agent runs.

\paragraph{Safety Fallbacks.}
If a router call fails or times out, the proxy defaults to the strong model; if experience retrieval is unavailable, the router falls back to zero-example inference, a regime directly covered by mixed-input training (Section~\ref{sec:4.3}).

\paragraph{Local Co-Located Deployment.}
The 4B router runs on a single local GPU ($\sim$10--12.5\,GB VRAM) co-located with the routing proxy, executing each check in one forward pass with negligible latency and compute overhead relative to execution models (Section~\ref{sec:6.1}).

\clearpage
\section{User Simulator Details}\label{app:B}

\subsection{Corpus and Behavioral Parameters}\label{app:B.1}

We estimate the simulator's behavioral parameters from 2,246 user turns in SWE-chat v2~\cite{baumann2026swechat}---sampled from 15,633 cleaned sessions (158,369 user turns) and re-annotated with \texttt{DeepSeek V4.1 Flash} (Table~\ref{tab:16}).

\begin{table}[htbp]
\centering
\caption{Empirical behavioral parameters from the re-annotated SWE-chat subset (2,246 user turns).}\label{tab:16}
\small
\renewcommand{\arraystretch}{1.18}
\begin{tabularx}{\linewidth}{>{\hsize=0.520\hsize\raggedright\arraybackslash}X>{\hsize=1.480\hsize\raggedright\arraybackslash}X}
\toprule[1.0pt]
\textbf{Statistic} & \textbf{Empirical Distribution} \\
\midrule
Transition matrix $\hat{P}(a \mid s)$ & After \emph{completion claim}: 38\% new task / edit / run, 16\% correct / challenge, 15\% clarify / ask question. After \emph{question to user}: 47\% confirm / continue \\
Utterance length (median) & New task / edit / run: 69 chars; clarify / ask question: 54; confirm / continue: 15; heavy right tail (p90 = 438 chars for new task / edit / run) \\
Consecutive corrections & 1 turn: 73\%; 2 turns: 16\%; $\ge 3$ turns: 11\% \\
User turns per session & Quantiles (p25 / p50 / p75 / p90): full cleaned corpus 2 / 4 / 10 / 23; re-annotated subset 3 / 5 / 11 / 25 \\
\bottomrule[1.0pt]
\end{tabularx}
\end{table}

\subsection{Deterministic Scheduling and Generation Rules}\label{app:B.3}

At each user turn $\ell$, a candidate action sampled from $\hat{P}(a \mid s_\ell)$ is governed by seven deterministic scheduling and guardrail rules:

\begin{itemize}
  \item \textbf{Information-visibility boundary.} The opening prompt retains all output paths, format specifications, and interface contracts. The reply generator sees only disclosed requirement slices and visible dialogue history, never the full original task description.
  \item \textbf{Inquiry and assumption resolution.} Whenever the agent asks a question, proposes an approach, or states an assumption, its message is matched against remaining undisclosed slices. Matching slices are supplied verbatim in response to the trailing context of the agent's reply; if none match and the specification leaves the choice open, the simulator replies ``up to you.''
  \item \textbf{Proposal scope gating.} Agent proposals are checked against task scope first: in-scope proposals within disclosed requirements are approved, whereas out-of-scope proposals are declined.
  \item \textbf{Suppression of ungrounded corrections.} Correction actions (\emph{correct / challenge} and \emph{provide logs / error}) are retained only when the agent reports an explicit visible error---triggering a ``please fix it'' reply---and are otherwise remapped to \emph{confirm / continue}. Although $\sim$16\% of real user replies following a completion claim are challenges, issuing them without access to hidden test outcomes could hint at silent bugs to a weak model or mislead a strong model that has already succeeded.
  \item \textbf{Progressive slice release.} When the agent claims completion without asking a question, \emph{confirm / continue} releases the next undisclosed slice, or terminates the session once all slices have been disclosed---never sending a bare ``continue'' prompt.
  \item \textbf{Verification and horizon caps.} Each session permits at most one verification request and at most two additional user turns after all requirement slices have been disclosed.
  \item \textbf{Pre-send guardrail audit.} Before transmission, an independent verifier blocks task alterations, premature slice disclosure, test-suite hints, and meta-benchmark phrasing that betrays a written specification (e.g., ``the task requires\dots''). Failing drafts are regenerated up to a retry cap before falling back to a deterministic safe template.
\end{itemize}

\end{document}